\documentclass[letterpaper]{article} 
\usepackage{aaai2027}  
\usepackage[hyphens]{url}  
\usepackage{graphicx} 
\usepackage{natbib}  
\usepackage{caption} 
\usepackage{algorithm}
\usepackage{algorithmic}
\usepackage{multirow}
\usepackage{amssymb} 
\usepackage{amsmath}
\usepackage{booktabs}
\usepackage{tabularx}
\usepackage{booktabs}
\usepackage{xcolor}
\usepackage{graphicx}

\usepackage{newfloat}
\usepackage{listings}
\DeclareCaptionStyle{ruled}{labelfont=normalfont,labelsep=colon,strut=off} 
\floatstyle{ruled}
\newfloat{listing}{tb}{lst}{}
\floatname{listing}{Listing}

\usepackage{booktabs}
\usepackage{tabularray}
\usepackage{arydshln}
\usepackage{array}
\usepackage{amsmath}
\usepackage{graphicx}
\usepackage{booktabs}
\usepackage{listings}
\usepackage{placeins}
\usepackage{xcolor}
\usepackage{listings}
\usepackage{placeins}

\definecolor{jsonbg}{RGB}{248,248,248}
\definecolor{jsonframe}{RGB}{210,210,210}

\lstdefinestyle{jsonstyle}{
    basicstyle=\ttfamily\scriptsize,
    backgroundcolor=\color{jsonbg},
    frame=single,
    rulecolor=\color{jsonframe},
    numbers=left,
    numberstyle=\tiny\color{gray},
    numbersep=6pt,
    breaklines=true,
    breakatwhitespace=false,
    columns=fullflexible,
    keepspaces=true,
    showstringspaces=false,
    tabsize=2,
    xleftmargin=1.5em,
    framexleftmargin=1.2em
}

\title{EntityStory: Entity-Memory-Guided Multi-Agent Story Visualization with Character and Object Consistency}
\author{
    Cheng Cheng
}
\affiliations{
    Department of Computer Science and Software Engineering\\
    Concordia University\\
    Montreal, Quebec, Canada\\
    cheng.cheng.20171@mail.concordia.ca
}

\begin{document}

\maketitle

\begin{abstract}
Story visualization requires coherent image sequences that preserve main
characters, supporting characters, recurring objects, and their scene-dependent
presence. Existing methods remain limited by input rigidity,
manual specification, and prompt constraint, making it
difficult to directly model complete stories, automatically derive
entity-specific consistency requirements, and update prompts across long
narratives. This paper proposes \textbf{EntityStory}, an entity-memory-guided
framework that formulates story visualization as a scene-dependent entity
consistency problem. EntityStory comprises five specialized components: an
Entity Memory Architect, an MLLM Orchestrator, a
Prompt Engineer, a Tool Adapter, and a
Scene Verifier. The Entity Memory Architect constructs structured entity memory directly from
a complete story, automatically extracting entity attributes, relations, and
scene-dependent states into a scene-entity matrix. The remaining components
retrieve scene-relevant memory, construct generation and editing prompts, execute
visual tools, and verify the results. Experiments show improved
supporting-character consistency, object presence, entity completeness, and
text--image alignment, with competitive main-character consistency and visual
quality.
\end{abstract}

\begin{links}
    \link{Code and Datasets}{https://github.com/Hahappyppy2024/EntityStory}
\end{links}

\section{Introduction}
Story visualization aims to generate a sequence of images from a story~\cite{li2019storygan,pan2024synthesizing,he2024dreamstory}.
A useful story visualization system should not only produce visually appealing individual images, but also make the visual story easy to follow across scenes.
This requires entity-level continuity: main characters should remain recognizable, supporting characters should preserve their distinctive attributes, and recurring objects should remain identifiable when they reappear.
However, current systems still struggle with this requirement.
The same character may be rendered with different identities across scenes, supporting characters may lose their visual attributes, and recurring objects may disappear or change form without narrative justification.

The difficulty lies in modeling entity-specific and scene-dependent consistency requirements.
Main characters may appear throughout a story, while supporting characters and objects may disappear for several scenes and later return.
Characters need to preserve identity-related attributes such as appearance, clothing, and role, whereas objects should remain recognizable even when their states change with the story.
Since entity presence is scene-dependent, story visualization requires explicit modeling of what each entity is, when it should appear, and how it should be depicted in each scene.

Recent work has made important progress in improving visual consistency in story generation.
StoryDiffusion and ConsiStory employ attention-based mechanisms to maintain subject consistency across generated images~\cite{zhou2024storydiffusion,tewel2024trainingfree}.
DreamStory further combines LLM-based story direction with multi-subject consistent diffusion for open-domain story visualization~\cite{he2024dreamstory}.
More recent LLM- and agent-guided systems use story parsing, planning, and verification to improve character consistency and narrative coherence~\cite{shen2025storygptv,zhou2025agentstory,meng2026logistory}.

Despite this progress, existing methods still face three limitations.
\textbf{1. Input Rigidity.}
They often require stories to be converted into predefined scene-level or subject-level formats, rather than directly modeling a complete story.
\textbf{2. Manual Specification.}
Their consistency mechanisms rely heavily on explicit subject attributes and predefined subject categories.
\textbf{3. Prompt Constraint.}
Their length-limited and fixed prompt inputs make it difficult to preserve all relevant entities, relations, and evolving states in long stories, or to update scene prompts according to generation results and user instructions.

Together, these limitations indicate that existing methods do not explicitly model all story entities and their scene-dependent roles.
Although they improve subject or main-character consistency, they provide limited support for tracking supporting characters, recurring objects, and entity presence across scenes.
As a result, a generated sequence may preserve the main character while omitting a supporting character, altering a recurring object, or introducing entities into inappropriate scenes.

\begin{figure*}[!t]
    \centering
    \includegraphics[width=\textwidth]{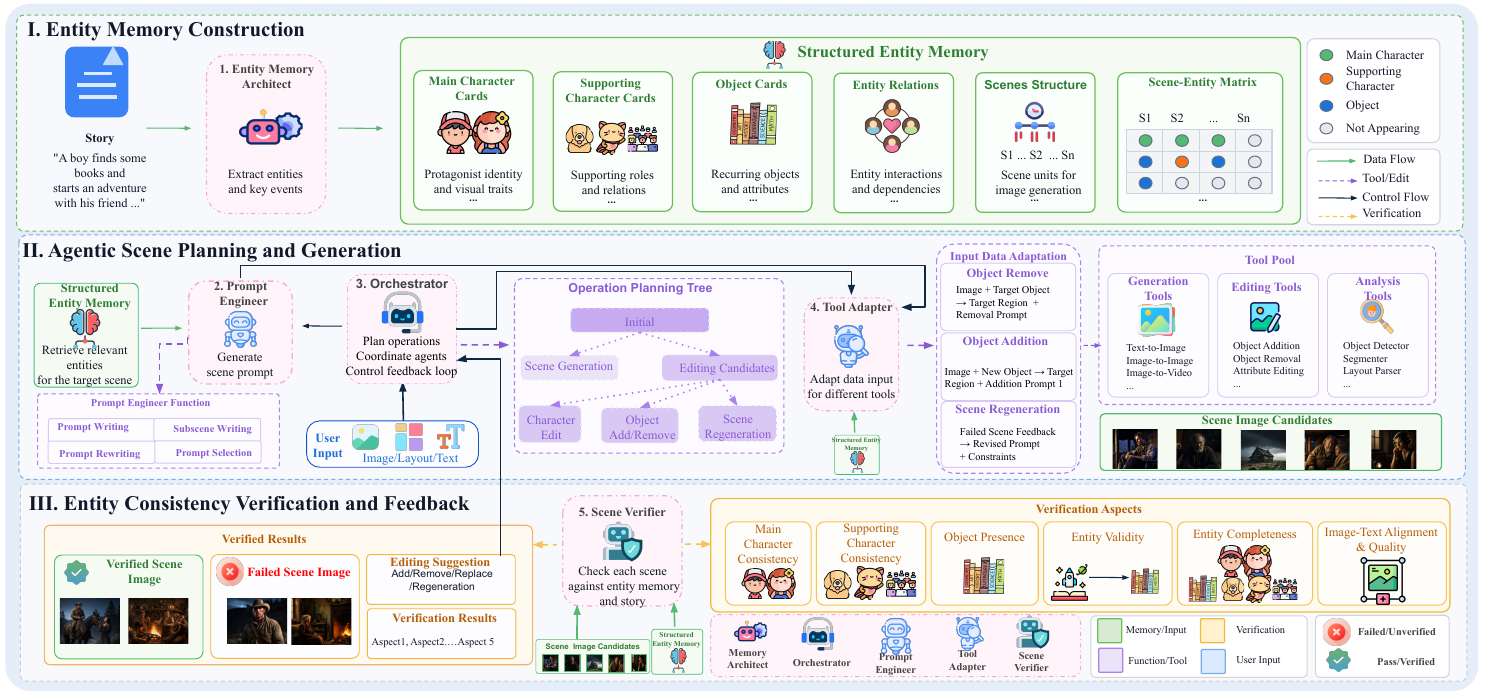}
    \caption{Overview of \textbf{EntityStory}, an entity-memory-guided
    framework for story visualization. The framework first constructs
    structured entity memory from the input story, including character
    cards, object cards, entity relations, scene structure, and a
    scene-entity matrix. It then uses a multi-agent pipeline for scene
    prompt generation, operation planning, tool adaptation, image
    generation/editing, and entity consistency verification with feedback.}
    \label{fig:method}
\end{figure*}

This paper proposes \textbf{EntityStory}, an entity-memory-guided framework for entity-aware story visualization.
Instead of treating story visualization as a subject-consistency problem, EntityStory formulates it as a scene-dependent entity consistency problem involving main characters, supporting characters, and recurring objects.
To address input rigidity, EntityStory directly takes a complete story as input and constructs a structured entity memory that records entity attributes, roles, relations, scene structure, and scene-dependent states.
To reduce manual specification, these entity representations are derived from the story rather than relying only on manually specified subject attributes or predefined subject categories.
To mitigate prompt constraint, EntityStory separates long-range entity information from individual scene prompts through a scene-entity matrix, which specifies what entities should appear in each scene and how they should be preserved.
During generation and editing, the framework retrieves scene-relevant memory to construct or revise prompts.
When the verifier detects missing or inconsistent entities, EntityStory reads the memory again and updates the editing prompt with the required entity attributes, relations, and scene-specific constraints. Experiments show that EntityStory improves supporting-character consistency,
object presence, entity completeness, and text-image alignment, while
maintaining competitive main-character consistency and visual quality.

The main contributions are summarized as follows:
\begin{itemize}
    \item A scene-dependent entity consistency formulation covering characters
    and recurring objects.
    \item A structured entity memory and scene--entity matrix for persistent and
    scene-specific entity information.
    \item A memory-guided generation and refinement pipeline evaluated across
    consistency, completeness, alignment, and visual quality.
\end{itemize}


\section{Related Work}

\paragraph{Story Visualization and Consistent Generation.}
Story visualization aims to generate coherent image sequences 
from narrative text. Early diffusion-based methods improve 
semantic and temporal consistency by conditioning generation 
on contextual information, such as RCDMs~\cite{shen2025rcdm}. 
StoryDiffusion preserves subjects across long image and video 
sequences through consistent self-attention~\cite{zhou2024storydiffusion}. 
More recent work extends story visualization to open-domain 
and multi-subject settings. DreamStory introduces an LLM-guided 
multi-subject consistent diffusion framework and the DS-500 
benchmark~\cite{he2025dreamstory}. However, these methods mainly 
emphasize subject or character consistency, while recurring 
objects and scene-level entity completeness are less explicitly 
modeled.

\paragraph{LLM- and Agent-Guided Story Visualization.}
LLMs have been used to parse stories, resolve references, 
and guide visual generation. StoryGPT-V aligns LLM 
representations with a trained character-aware diffusion 
model for character consistency~\cite{shen2025storygptv}. 
VisAgent employs a training-free multi-agent framework for 
narrative distillation, layered prompt refinement, and scene 
composition~\cite{kim2025visagent}.
AgentStory focuses on multi-subject generation and refinement 
rather than a structured-memory-guided agentic loop integrating 
planning, verification, feedback, and correction~\cite{zhou2025agentstory}. 
LogiStory introduces causal planning and verification but does 
not explicitly provide an extensible tool interface for 
integrating different image generation, editing, and analysis 
tools~\cite{meng2026logistory}. 
In contrast, EntityStory explicitly organizes main characters, 
supporting characters, and recurring objects through Structured 
Entity Memory and a Scene--Entity Matrix, and integrates an 
extensible Tool Adapter into an agentic verification--correction 
loop for tool selection, input adaptation, coordinated execution, 
entity-level verification, and targeted correction.

\paragraph{Agentic Video Storytelling.}
MovieAgent plans films hierarchically using a predefined 
character bank with reference images~\cite{movieagent2025}. 
ViMax maintains cross-shot consistency by propagating references 
from generated anchor shots~\cite{vimax2026}. 
Co-Director employs global creative optimization and local 
multimodal refinement for video storytelling~\cite{codirector2026}. 
These frameworks address different aspects of visual storytelling. 
EntityStory instead constructs entity memory directly from 
narrative text and maintains cross-scene entity consistency 
and completeness through structured entity tracking, explicit 
scene-dependent constraints, verification, and targeted correction.

\paragraph{Backbone Models and Evaluation.}
Backbone text-to-image models such as SDXL~\cite{podell2024sdxl} and Playground v2.5~\cite{li2024playground} provide strong image generation capability, but they do not directly address long-range entity planning in story visualization. EntityStory instead serves as a memory-guided planning, editing, and verification layer on top of image generation tools. Its evaluation extends beyond CLIP-T~\cite{radford2021learning} and subject consistency metrics such as DS~\cite{he2025dreamstory} by additionally measuring supporting character consistency, object presence, and entity completeness.

\section{Methodology}
This section presents the Structured Entity Memory, Multi-Agent Framework,
Generation--Verification--Refinement Loop, and the Tool Pool for Tool Adapter.

\subsection{Structured Entity Memory}

The Entity Memory Architect transforms a complete story into structured entity
memory that separates persistent entity information from scene-dependent visual
requirements. The memory models three entity categories: main characters,
supporting characters, and relevant objects. Main and supporting
characters are distinguished according to their narrative roles rather than
their entity types. Accordingly, both human and non-human entities may function as main or supporting characters.

The structured entity memory contains six components:
Main Character Cards, Supporting Character Cards,
Object Cards, Entity Relations, Scene Structure, and
the Scene-Entity Matrix. \textbf{Main Character Cards} represent
characters that are central to the principal events or narrative development.
Each card stores persistent identity information, including the character's
name or semantic identity, entity type, appearance, clothing or other visual
attributes, narrative role, and distinctive visual cues.
\textbf{Supporting Character Cards} represent characters that participate in
the story in secondary roles. They store the identity and visual attributes
needed to preserve each character's recognizability whenever the character
appears. \textbf{Object Cards} represent visually identifiable objects that
recur across scenes, are associated with particular characters, or play an
important role in story events. Each card records the object's identity,
appearance, narrative function, and distinctive visual properties.

\textbf{Entity Relations} record persistent relationships among entities, such
as ownership, kinship, and long-term association. \textbf{Scene Structure}
represents the global context of each scene, including its setting, event,
temporal context, and visual focus. The \textbf{Scene--Entity Matrix} connects
the persistent entity memory with individual scenes. For each scene, it
specifies the entities that should appear and records their scene-dependent
actions, states, interactions, and spatial relationships.

The structured entity memory serves as a shared information source that can be
accessed by each agent when needed. During prompt construction, generation,
editing, and verification, the relevant entity cards, relations, scene structure,
and scene--entity matrix entries are retrieved according to the requirements of
the current task.

\subsection{Multi-Agent Framework}

The framework consists of five agents: the Entity Memory Architect,
MLLM Orchestrator, Prompt Engineer, Tool Adapter,
and Scene Verifier. These agents are responsible for
story-level memory construction, scene coordination, prompt construction, tool
execution, and image verification, respectively.

Given a complete story, the framework first constructs a Structured Entity
Memory. For each target scene, it retrieves the relevant scene and entity
information, constructs a generation prompt, and generates an initial image.
The Verifier then checks the image against the scene requirements. If the image
fails verification, the reported corrections are combined into an editing or
regeneration request. This process continues until the image passes verification
or reaches the maximum number of refinement rounds. The five agentic components are instantiated with a shared foundation model,
with their specific roles defined through task-specific instructions and
structured input-output schemas.

\paragraph{Entity Memory Architect.}

The Entity Memory Architect takes the complete story as input and
constructs a Structured Entity Memory. It divides the story into visually
coherent scenes and identifies the entities that should be tracked across them,
including main characters, supporting characters, and visually important
objects. For each recurring entity, it creates a concise canonical description
using information supported by the complete story. Unsupported visual details
are not introduced.

The memory contains six components. Main Character Cards,
Supporting Character Cards, and Object Cards store persistent
entity identities and visual attributes. Entity Relations record
persistent relationships among entities. Scene Structure describes each
scene's setting, event, time, and visual focus, while the
Scene--Entity Matrix specifies required entities and their
scene-dependent actions, states, interactions, and spatial relationships.

Constructed once per story, the memory is shared across scenes and accessed by
agents as needed for prompt construction, generation, editing, and verification.

\paragraph{MLLM Orchestrator.}

The MLLM Orchestrator coordinates scene generation and refinement.
For each scene, it provides the scene
requirements to the Prompt Engineer for prompt construction. The
resulting prompt is passed to the Tool Adapter, which invokes an
appropriate tool to generate the initial image.

The generated image is evaluated by the Scene Verifier, which identifies
inconsistencies and suggests corrections. The Orchestrator then integrates the
verification feedback with User Input, such as textual instructions,
reference images, and spatial constraints. It removes redundant or conflicting
operations and passes the resulting refinement plan to the Prompt Engineer and
Tool Adapter for editing or regeneration. The refined image is subsequently
returned to the Scene Verifier for further evaluation.

\paragraph{Prompt Engineer.}
The Prompt Engineer receives the target scene and relevant entities
retrieved from the Structured Entity Memory. It supports four
functions: Prompt Writing, Subscene Writing, Prompt
Rewriting, and Prompt Selection. Prompt Writing constructs the
initial generation prompt, while Subscene Writing produces focused descriptions
for complex scene elements. After the initial verification, Prompt Rewriting
revises the prompt using verification feedback and User Input, and
Prompt Selection selects the prompt appropriate for the current refinement task
and tool.

\paragraph{Tool Adapter.}

The Tool Adapter converts the instruction produced by the Prompt
Engineer into the input format required by a concrete image tool. It also checks
whether the selected tool supports the requested operation.

For text-to-image generation, the Tool Adapter supplies the generation prompt
and model settings, such as the image resolution, random seed, and number of
inference steps. For image editing, it supplies both the current candidate
image and the editing instruction.

Because image models have different prompt-length and input-format
requirements, the Tool Adapter compresses or trims an overlong prompt when
necessary. During this process, it prioritizes the required entities, actions,
relationships, and main visual content. It may also add tool-specific
preservation or anatomical constraints required by an editing operation. The Tool Adapter executes the selected tool and returns a new candidate image for the Verifier to check.

\paragraph{Scene Verifier.}
The Scene Verifier evaluates each candidate image against the
scene-level memory, Scene Specification, and generation prompt. As
shown in Figure~\ref{fig:method}, it examines Main Character
Consistency, Supporting Character Consistency, Object
Presence, Entity Validity, Entity Completeness, and
Image--Text Alignment and Visual Quality. It returns a pass/fail
decision and structured correction suggestions specifying the affected entity
or region, detected error, required change, and operation type.

The Orchestrator prioritizes and combines these suggestions for the next tool
call. The candidate is accepted when no critical inconsistency remains;
otherwise, refinement continues until verification succeeds or the refinement
budget is exhausted.

\subsection{Generation, Verification, and Refinement Loop}

Given the Structured Entity Memory and a target scene, each scene is processed
through a generation--verification--refinement loop.

\textbf{Initial generation.}
The Prompt Engineer constructs a generation prompt using the target scene and
relevant entity memory. The Tool Adapter adapts the prompt to the selected
text-to-image model and generates an initial candidate.

\textbf{Verification.}
The Scene Verifier evaluates the candidate against the relevant entity memory
and generation prompt. It returns a pass/fail decision, detected
inconsistencies, and suggested corrections.

\textbf{Refinement planning.}
If the initial verification fails, the Orchestrator combines the verification
feedback with \textbf{User Input}, which may include textual instructions,
reference images, and spatial constraints. It removes redundant or conflicting
corrections and orders the remaining operations by priority and dependency.

\textbf{Refinement.}
The Prompt Engineer converts the refinement plan into a self-contained editing
instruction or a revised generation prompt. The Tool Adapter then edits the
current candidate or generates a new one using the selected tool. The resulting
image is verified again against the entity memory, prompt, and applicable
User Input.

The loop terminates when verification succeeds and no additional user
refinement is requested, or when the maximum number of refinement rounds is
reached.

\subsection{Tool Pool}

The framework uses an extensible tool pool for image generation and editing.
Generation tools create or regenerate scene images, while editing tools correct
localized entity errors. The Tool Adapter converts agent instructions into tool-specific inputs, including prompts,
resolution, reference images, and model parameters, and standardizes the
resulting outputs. This design allows tools to be replaced without modifying
other framework components. In the implementation, Playground v2.5 performs
generation and regeneration, while Qwen-Image-Edit-Plus performs editing.

\begin{table}
\centering
\caption{An extensible tool pool for multi-agent visual storytelling framework.}
\label{tab:tool_pool}
\begin{tblr}{
  row{1} = {font=\bfseries},
  row{2} = {c,font=\bfseries},
  row{6} = {c,font=\bfseries},
  row{11} = {c,font=\bfseries},
  cell{2}{1} = {c=2}{},
  cell{6}{1} = {c=2}{},
  cell{11}{1} = {c=2}{},
  hlines,
  hline{1,15} = {-}{0.08em},
  hline{2-3,6-7,11-12} = {-}{0.05em},
  hline{4-5,8-10,13-14} = {-}{dotted},
}
Capability          & Representative Tools                                              \\
Generation Tools    &                                                                   \\
Text-to-Image       & {SDXL~\cite{podell2023sdxl},\\Playground~\cite{li2024playground}} \\
Image-to-Image      & {Stable Diffusion~\\\cite{rombach2022high}}                       \\
Layout-to-Image     & LMD~\cite{lian2023llmgrounded}                                    \\
Image Editing Tools &                                                                   \\
Object Addition     & AnyDoor~\cite{chen2024anydoor}                                    \\
Object Removal      & LaMa~\cite{suvorov2022lama}                                       \\
Attribute Editing   & DiffEdit~\cite{couairon2023diffedit}                              \\
Entity Editing      & {Qwen-image-edit-plus~\\\cite{wu2025qwenimage}}                    \\
Supporting Tools    &                                                                   \\
Object Detection    & Grounding DINO~\cite{liu2023groundingdino}                        \\
Object Segmentation & SAM~\cite{kirillov2023segmentanything}                            \\
Layout Generation   & LayoutGPT~\cite{feng2023layoutgpt}                                
\end{tblr}
\end{table}

\section{Experiment}

\subsection{Evaluation Dataset}

The evaluation is conducted on the DreamStory DS-500
benchmark~\citep{he2025dreamstory}, an open-domain dataset for evaluating
multi-subject consistency in story visualization. DS-500 is selected because
it contains complete, naturally written stories rather than synthetic or
independently constructed scene prompts, providing realistic narrative
settings for evaluating cross-scene entity consistency. Among the 100
available stories, the first 80 in the original dataset ordering are selected,
independently of the generation results. At most eight scenes are retained per
story, while all available scenes are included for stories containing fewer
than eight scenes, yielding 498 scene prompts in total.

\subsection{Implementation Details}

All methods are evaluated on 498 scene prompts, generating one $1024 \times
1024$ image per scene. Official baseline implementations and recommended
inference settings are used, with the random seed fixed to 42 when supported.
EntityStory uses Playground v2.5~\cite{li2024playground} for initial generation
with 30 inference steps and a guidance scale of 3.0, and
Qwen-Image-Edit-Plus for editing.
The agents are
implemented using Qwen3.6-27B with task-specific instructions and predefined
JSON schemas. Structured entity memory guides prompt construction, while the
Verifier identifies missing or inconsistent entities and provides feedback for
editing or regeneration. Refinement is limited to two rounds.

\paragraph{Baselines.}
EntityStory is compared with four representative baselines.
\textbf{SDXL}~\cite{podell2023sdxl} and
\textbf{Playground v2.5}~\cite{li2024playground} are text-to-image models
that generate each scene independently from its textual description.
\textbf{ConsiStory}~\cite{tewel2024consistory} is a training-free method
designed to preserve subject identity across generated images.
\textbf{DreamStory}~\cite{he2025dreamstory} is a story visualization method
that improves subject consistency through subject-driven generation.

\paragraph{Baseline Input Protocol.}
For a controlled comparison, the Prompt Engineer produces a fixed
scene-specific prompt for each of the 498 target scenes. The same prompt is
provided to all methods, so the evaluation focuses on generation and
consistency-maintenance mechanisms rather than prompt construction. Only
model-specific formatting is adapted, without changing semantic content.

\paragraph{Computing Infrastructure.}
All experiments are conducted on a server equipped with two virtual GPUs,
each with 32\,GB of memory, 24 virtual CPU cores based on an Intel Xeon
Platinum 8260 processor at 2.40\,GHz, and 124\,GB of system memory.
The server runs Ubuntu 22.04 with Python 3.12, CUDA 12.1, and PyTorch 2.3.0.

\subsection{Quantitative Comparison}

\paragraph{Evaluation Metrics.}

The available outputs of each method within a fixed target set are evaluated
using six metrics: CLIP-T, Main-DS, Supp-DS, Obj-P, Entity-Comp, and AES.
All methods use the same scene descriptions and entity annotations.
When an output image is unavailable for a method, it is excluded rather than
assigned a score of zero.

\textbf{CLIP-T} measures the semantic alignment between a generated image
and its corresponding scene description. The cosine similarity is computed
between the image and text embeddings extracted by CLIP
ViT-B/16~\cite{radford2021learning}. A higher score indicates stronger
alignment between the generated image and the scene description.

\textbf{Main-DS} and \textbf{Supp-DS} measure the cross-scene consistency
of main and supporting characters, respectively. Following
DreamStory~\cite{he2024dreamstory}, GroundingDINO~\cite{liu2024grounding}
is first used to locate each required character. The detected bounding box
is expanded by 10\% and cropped from the generated image. For a character
appearing in multiple scenes, the DreamSim
distance~\cite{fu2023dreamsim} is computed between every pair of available
scene crops and converted into a similarity score:
\[
DS(e)=\frac{1}{|P_e|}
\sum_{(i,j)\in P_e}
\left(
1-d_{\mathrm{DreamSim}}
\left(I_i^e,I_j^e\right)
\right),
\]
where $I_i^e$ and $I_j^e$ are the detected crops of entity $e$ in scenes
$i$ and $j$, and $P_e$ contains all scene pairs in which the entity is
required and both method outputs are available. If the output images are
available but the required character is not detected in one or both images,
the corresponding pair receives a score of zero. This prevents missed
characters from artificially increasing the consistency score. Main-DS and
Supp-DS are obtained by averaging the entity-level scores of main and
supporting characters, respectively.

\textbf{Object Presence (Obj-P)} measures the proportion of required object
entities detected in a generated image. For scene $i$, it is defined as
\[
Obj\text{-}P_i =
\frac{
\sum_{e\in O_i^{req}}
\mathbb{I}[e\text{ is detected}]
}{
|O_i^{req}|
},
\]
where $O_i^{req}$ denotes the required object entities in scene $i$.
Scenes without required objects are excluded from this metric.

\textbf{Entity Completeness (Entity-Comp)} measures the proportion of all
required entities present in a scene, including main characters, supporting
characters, and objects:
\[
Entity\text{-}Comp_i =
\frac{
\sum_{e\in E_i^{req}}
\mathbb{I}[e\text{ is detected}]
}{
|E_i^{req}|
},
\]
where $E_i^{req}$ denotes all required entities in scene $i$. Unlike Obj-P,
Entity-Comp evaluates the completeness of the entire scene.

\textbf{Aesthetic Score (AES)} evaluates the predicted visual quality of
each generated image using the Improved Aesthetic Predictor. The predictor
applies a learned multilayer perceptron to normalized CLIP ViT-L/14 image
features, with a higher score indicating better predicted aesthetic quality.

For Obj-P and Entity-Comp, GroundingDINO is queried separately for each
required entity. A box threshold of 0.30 and a text threshold of 0.25 are
used. Highly overlapping detection candidates with an intersection over
union of at least 0.70 are grouped, after which one-to-one matching is
performed between required entities and detection groups. Consequently,
one detection group cannot be assigned to multiple required entities.

For CLIP-T, Obj-P, Entity-Comp, and AES, scene-level scores are first
averaged within each story and then macro-averaged across stories. For
Main-DS and Supp-DS, pairwise scores are first averaged for each entity,
then across entities of the corresponding role within each story, and
finally macro-averaged across stories.

\begin{table*}[t]
\centering
\normalsize
\renewcommand{\arraystretch}{1.25}
\setlength{\tabcolsep}{3pt}

\begin{tabular*}{\textwidth}{
@{\extracolsep{\fill}}
>{\raggedright\arraybackslash}p{0.37\textwidth}
cccccc@{}
}
\toprule
\textbf{Method}
& \textbf{CLIP-T}$\uparrow$
& \textbf{Main-DS}$\uparrow$
& \textbf{Supp-DS}$\uparrow$
& \textbf{Obj-P}$\uparrow$
& \textbf{Entity-Comp}$\uparrow$
& \textbf{AES}$\uparrow$ \\
\midrule

SDXL~\cite{podell2024sdxl}
& \textbf{0.303}
& 0.405
& 0.388
& 0.895
& 0.934
& 6.366 \\
\hdashline[2pt/3pt]

Playground v2.5~\cite{li2024playground}
& 0.297
& 0.457
& 0.392
& 0.867
& 0.928
& \textbf{6.462} \\
\hdashline[2pt/3pt]

ConsiStory~\cite{tewel2024consistory}
& 0.293
& 0.480
& 0.395
& \textbf{0.910}
& 0.938
& 6.284 \\
\hdashline[2pt/3pt]

DreamStory~\cite{he2025dreamstory}
& 0.293
& \underline{0.516}
& 0.372
& 0.898
& \textbf{0.940}
& 6.389 \\
\hdashline[2pt/3pt]

StoryDiffusion~\cite{zhou2024storydiffusion}
& 0.243
& 0.317
& 0.335
& 0.770
& 0.837
& 6.130 \\
\hdashline[2pt/3pt]

StoryGPT-V~\cite{shen2025storygptv}
& 0.237
& 0.400
& 0.338
& 0.809
& 0.870
& 4.696 \\
\hdashline[2pt/3pt]

AgentStory~\cite{zhou2025agentstory}
& 0.252
& 0.455
& \textbf{0.449}
& 0.720
& 0.858
& 6.420 \\
\hdashline[2pt/3pt]

LogiStory~\cite{meng2026logistory}
& 0.276
& 0.385
& 0.300
& 0.862
& 0.931
& \underline{6.657} \\
\hdashline[2pt/3pt]

\textbf{EntityStory}
& \underline{0.320}
& \textbf{0.514}
& \underline{0.488}
& \underline{0.973}
& \underline{0.985}
& 6.329 \\

\bottomrule
\end{tabular*}
\caption{
Quantitative comparison with representative story visualization
methods. Higher values indicate better performance for all
metrics. The best and second-best distinct scores are
underlined and highlighted in bold, respectively.
}
\label{tab:quantitative_results}
\end{table*}

\begin{table*}[t]
\centering
\normalsize
\renewcommand{\arraystretch}{1.25}
\setlength{\tabcolsep}{3pt}

\begin{tabular*}{\textwidth}{
@{\extracolsep{\fill}}
>{\raggedright\arraybackslash}p{0.37\textwidth}
cccccc@{}
}
\toprule
\textbf{Variant}
& \textbf{CLIP-T}$\uparrow$
& \textbf{Main-DS}$\uparrow$
& \textbf{Supp-DS}$\uparrow$
& \textbf{Obj-P}$\uparrow$
& \textbf{Entity-Comp}$\uparrow$
& \textbf{AES}$\uparrow$ \\
\midrule

Playground v2.5
& 0.297
& 0.457
& 0.392
& 0.867
& 0.928
& 6.462 \\
\hdashline[2pt/3pt]

Verifier + Regeneration
& 0.310
& \underline{0.514}
& 0.476
& 0.921
& \textbf{0.961}
& 6.439 \\
\hdashline[2pt/3pt]

Verifier + Editing (1 Round)
& 0.312
& \textbf{0.511}
& \textbf{0.481}
& \textbf{0.966}
& \underline{0.985}
& 6.344 \\
\hdashline[2pt/3pt]

w/o Scene--Entity Matrix
& \textbf{0.325}
& 0.414
& 0.123
& 0.859
& 0.914
& \textbf{6.651} \\
\hdashline[2pt/3pt]

Raw Story Only
& \textbf{0.325}
& 0.413
& 0.401
& 0.830
& 0.895
& 6.647 \\
\hdashline[2pt/3pt]

Fact-Preserving Flat Memory
& \underline{0.327}
& 0.463
& 0.231
& 0.900
& 0.952
& 6.643 \\
\hdashline[2pt/3pt]

Single Agent, Full Memory
& 0.323
& 0.418
& 0.436
& 0.893
& 0.927
& \underline{6.657} \\
\hdashline[2pt/3pt]

\textbf{EntityStory (Full)}
& 0.320
& \underline{0.514}
& \underline{0.488}
& \underline{0.973}
& \underline{0.985}
& 6.329 \\

\bottomrule
\end{tabular*}
\caption{
Ablation study of EntityStory on refinement strategies,
scene-level entity planning, memory access and representation,
and agent architecture. The full configuration uses
verifier-guided editing for up to two refinement rounds.
The best and second-best distinct scores are underlined
and highlighted in bold, respectively.
}
\label{tab:ablation}
\end{table*}

\paragraph{Evaluation Results.}
Table~\ref{tab:quantitative_results} shows that EntityStory
achieves the best performance on four of the six metrics
and the second-best performance on Main-DS. Compared with
the strongest baseline for each metric, EntityStory improves
CLIP-T from 0.303 to 0.320, Supp-DS from 0.449 to 0.488,
Obj-P from 0.910 to 0.973, and Entity-Comp from 0.940 to
0.985, corresponding to relative improvements of 5.6\%,
8.7\%, 6.9\%, and 4.8\%, respectively.

The improvement in Supp-DS over AgentStory highlights
the effectiveness of EntityStory in maintaining supporting
character consistency. The improvements in Obj-P and
Entity-Comp further indicate its ability to preserve
scene-required objects and entities. Meanwhile, the
highest CLIP-T score shows that these entity-related gains
are achieved without sacrificing global text--image
alignment relative to the evaluated baselines.

EntityStory also obtains a competitive Main-DS score of
0.514, only 0.002 below the best result of 0.516 achieved
by DreamStory. This suggests that extending consistency
modeling to supporting characters and recurring objects
does not substantially compromise main-character
consistency in the evaluated setting.

Although EntityStory does not achieve the highest AES
score, its score of 6.329 is within the range of the
evaluated baselines. Compared with LogiStory, which
achieves the highest AES score of 6.657, EntityStory
obtains higher scores on all five task-oriented metrics
but a lower AES score. This reveals a performance
trade-off between entity-oriented generation and
aesthetic quality.

Overall, the results highlight the effectiveness of
EntityStory in jointly addressing semantic alignment,
main and supporting character consistency, object
presence, and scene-level entity completeness.
However, these comparisons reflect end-to-end system
performance rather than performance under an identical
computational budget.

\paragraph{Ablation Study Results.}
Table~\ref{tab:ablation} presents the ablation results
of EntityStory, examining the effects of verification
and refinement, scene-level entity planning, structured
entity memory, memory representation, and agent
architecture.

\textbf{Effect of Verification and Refinement.}
Relative to Playground v2.5, verifier-guided regeneration
improves all five task-oriented metrics. Replacing
regeneration with one round of targeted editing further
increases CLIP-T, Supp-DS, Obj-P, and Entity-Comp from
0.310, 0.476, 0.921, and 0.961 to 0.312, 0.481, 0.966,
and 0.985, respectively, while slightly decreasing
Main-DS from 0.514 to 0.511. These results suggest that
targeted editing is more effective than regeneration
at correcting entity-presence errors, although it does
not improve every metric.

Compared with one round of targeted editing, allowing
up to two refinement rounds further improves CLIP-T,
Main-DS, Supp-DS, and Obj-P from 0.312, 0.511, 0.481,
and 0.966 to 0.320, 0.514, 0.488, and 0.973,
respectively, while maintaining Entity-Comp at 0.985.
These results suggest that additional refinement
opportunities can further improve semantic alignment,
character consistency, and object preservation.

Compared with the unrefined Playground v2.5 output,
the complete EntityStory configuration improves CLIP-T,
Main-DS, Supp-DS, Obj-P, and Entity-Comp from 0.297,
0.457, 0.392, 0.867, and 0.928 to 0.320, 0.514, 0.488,
0.973, and 0.985, respectively.

\textbf{Effect of the Scene--Entity Matrix.}
Removing the Scene--Entity Matrix reduces Main-DS,
Supp-DS, Obj-P, and Entity-Comp from 0.514, 0.488,
0.973, and 0.985 to 0.414, 0.123, 0.859, and 0.914,
respectively. The largest relative decrease is observed
in Supp-DS (74.8\%), highlighting the importance of
explicit scene-specific entity requirements, particularly
for supporting characters that appear intermittently
throughout a story.

These results suggest that global entity descriptions
alone are less effective than combining entity
descriptions with explicit scene-level entity planning.
The Scene--Entity Matrix complements structured entity
memory by specifying which entities are required
in each scene.

\textbf{Effect of Structured-Memory Access.}
Replacing structured entity memory with raw story text
reduces Main-DS, Supp-DS, Obj-P, and Entity-Comp from
0.514, 0.488, 0.973, and 0.985 to 0.413, 0.401, 0.830,
and 0.895, respectively. The largest absolute decrease
among these metrics is observed in Obj-P, which drops
by 0.143.

Despite retaining the same verification and refinement
settings, the raw-story configuration achieves lower
scores across all four entity-related metrics. These
results suggest that explicit entity memory provides
more effective guidance for entity tracking, verification,
and targeted correction than raw narrative text alone.

\textbf{Effect of Structured Memory Representation.}
To distinguish the contribution of memory organization
from that of additional entity information, the
fact-preserving flat-memory configuration retains the
same entity information in a flat textual representation.

Replacing structured entity memory with flat textual
memory reduces Main-DS, Supp-DS, Obj-P, and Entity-Comp
from 0.514, 0.488, 0.973, and 0.985 to 0.463, 0.231,
0.900, and 0.952, respectively. In particular, structured
entity memory achieves a relative improvement of 111.3\%
in Supp-DS over flat textual memory.

Since the entity information and verification and
refinement settings are preserved, these results suggest
that the benefits of structured entity memory arise
not only from the availability of entity information
but also from how this information is organized and
accessed within the agentic workflow.

\textbf{Effect of Agent Architecture.}
Replacing the specialized agent architecture with a
single execution agent while retaining full entity
memory reduces Main-DS, Supp-DS, Obj-P, and Entity-Comp
from 0.514, 0.488, 0.973, and 0.985 to 0.418, 0.436,
0.893, and 0.927, respectively.

Although the single-agent configuration has access
to full entity memory, it achieves lower scores across
all four entity-related metrics. These results suggest
that specialized agent roles and coordinated execution
can contribute to more effective entity-oriented
generation, verification, and refinement.

The modular architecture of EntityStory separates
memory construction, orchestration, prompt engineering,
tool adaptation, and entity consistency verification,
allowing specialized components to perform different
functions within the overall agentic workflow.

\textbf{Performance Trade-offs.}
Across all ablation configurations, the complete
EntityStory configuration achieves the best Supp-DS
and Obj-P scores and ties the best Main-DS and
Entity-Comp scores. However, it does not achieve the
highest CLIP-T or AES score.

Compared with Playground v2.5, the AES score of
EntityStory decreases from 6.462 to 6.329, corresponding
to a relative reduction of approximately 2.1\%.
Furthermore, fact-preserving flat textual memory
achieves the highest CLIP-T score of 0.327, while the
single-agent configuration achieves the highest AES
score of 6.657. Nevertheless, both configurations
underperform EntityStory on all four entity-related
metrics.

These observations indicate a trade-off between
entity-oriented refinement and other aspects of image
quality. Explicit entity requirements and targeted
corrections may constrain the flexibility of image
generation, potentially affecting global text--image
alignment or aesthetic quality. However, the primary
objective of EntityStory is to maintain cross-scene
entity consistency and scene-level entity completeness
rather than to maximize every evaluation metric
simultaneously.

\textbf{Overall Findings.}
The ablation results provide complementary evidence
for the contributions of the proposed framework.
The comparisons among refinement configurations
highlight the benefits of verifier-guided targeted
editing and iterative refinement.

The comparisons involving the Scene--Entity Matrix,
raw story text, and fact-preserving flat textual
memory retain identical verification and refinement
settings, providing evidence that the improvements
of EntityStory extend beyond verifier-guided editing
alone. Furthermore, the comparison with the single-agent
configuration suggests the potential benefits of
specialized agent roles and coordinated execution.

Together, these results support the integration of
structured entity memory, scene-level entity planning,
and an agentic verification--correction loop for
maintaining cross-scene entity consistency and
scene-level entity completeness.


\subsection{Qualitative Comparison}

\begin{figure}[t]
    \centering
    \includegraphics[width=1\linewidth]{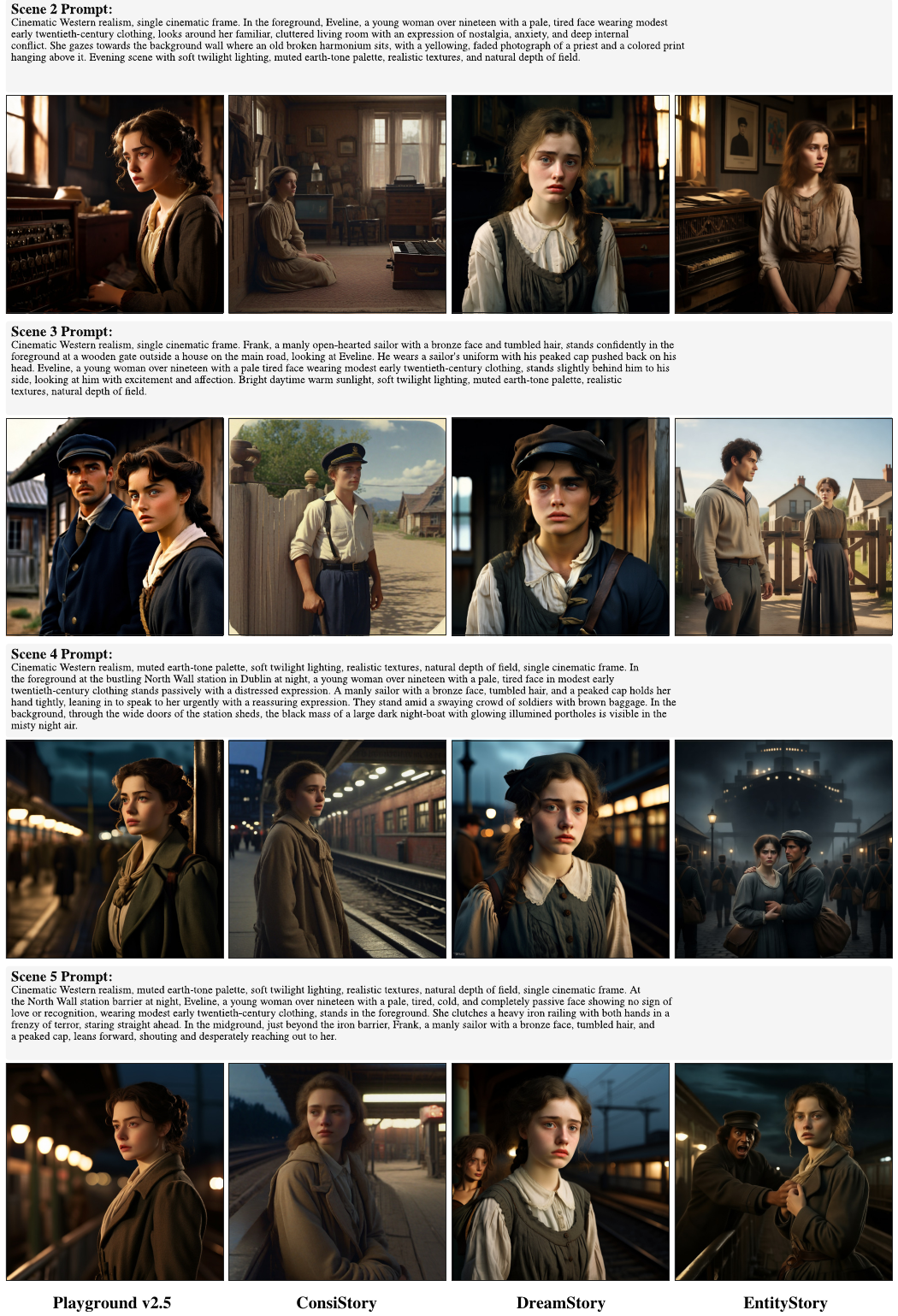}
\caption{
Qualitative comparison on four consecutive scenes from \textit{Eveline}.
Although all methods receive the same scene-specific prompts, several baselines
omit Frank or other required scene elements. EntityStory more completely
preserves the required characters and objects across the four scenes.
}
\label{fig:qualitative_comparison}
\end{figure}

Figure~\ref{fig:qualitative_comparison} compares four consecutive scenes from
\textit{Eveline}. All methods produce a plausible single-character depiction of
Eveline in Scene 2. However, the baselines show weaker coverage when multiple
entities are required. In Scene 3, ConsiStory and DreamStory omit Eveline, while
in Scenes 4 and 5, Playground v2.5 and ConsiStory omit Frank. DreamStory also
omits Frank and the night boat in Scene 4, and introduces a second figure in
Scene 5 whose identity does not clearly correspond to Frank.

EntityStory more consistently includes the scene-required characters across the
multi-entity scenes. It depicts both Eveline and Frank in Scenes 3 and 4 and is
the only method to include the departing night boat in Scene 4. It also retains
a second character in Scene 5, although Frank's identity and the specified
spatial interaction are not fully preserved. Overall, the comparison indicates
that EntityStory improves required-entity coverage and object presence,
consistent with its quantitative gains in Obj-P and Entity-Comp. Nevertheless,
fine-grained character identity and spatial relationships remain challenging.

\subsection{User Study}

A user study complements the automatic evaluation with human perceptual
judgments. Sixteen participants evaluate the results through a web-based
interface that anonymizes method identities and randomizes both the story order
and the method-label mapping for each participant. The evaluation includes four
complete stories containing 26 scenes. Each of the five methods, namely SDXL,
Playground v2.5, ConsiStory, DreamStory, and EntityStory, generates one image
sequence for each story, resulting in 20 sequences and 130 images in total.

For each story, participants view the complete sequence generated by each method
alongside the corresponding scene descriptions. They rate each sequence on a
five-point Likert scale according to \textbf{visual quality},
\textbf{character consistency}, \textbf{text--image alignment}, and
\textbf{entity completeness}. Participants also select their overall preferred
sequence for each story. For each evaluation criterion, differences among the
methods are analyzed using the Friedman test, followed by pairwise Wilcoxon
signed-rank tests with Holm correction.

\begin{table}[t]
\centering
\small
\caption{Human evaluation results from 16 participants. Ratings are
reported on a five-point Likert scale. Higher values are better.}
\label{tab:user_study}

\textbf{(a) Visual Quality and Character Consistency}

\vspace{2pt}
\begin{tabular}{lcc}
\toprule
Method & Visual Quality & Character Consistency \\
\midrule
SDXL              & 2.66 & 2.89 \\
Playground v2.5   & 2.59 & 2.48 \\
ConsiStory        & 2.09 & 2.23 \\
DreamStory        & 2.05 & 2.11 \\
\textbf{EntityStory}
                  & \textbf{3.31} & \textbf{3.44} \\
\bottomrule
\end{tabular}

\vspace{7pt}

\textbf{(b) Text Alignment, Entity Completeness, and Preference}

\vspace{2pt}
\begin{tabular}{lccc}
\toprule
Method & Text Align. & Entity Comp. & Preference \\
\midrule
SDXL              & 2.66 & 2.77 & 15 (23.4\%) \\
Playground v2.5   & 2.48 & 2.44 & 6 (9.4\%) \\
ConsiStory        & 2.23 & 2.11 & 0 (0.0\%) \\
DreamStory        & 2.06 & 2.09 & 0 (0.0\%) \\
\textbf{EntityStory}
                  & \textbf{3.36}
                  & \textbf{3.53}
                  & \textbf{43 (67.2\%)} \\
\bottomrule
\end{tabular}

\vspace{3pt}
\begin{minipage}{0.96\columnwidth}
\footnotesize
Preference is reported over 64 story-level decisions
(16 participants $\times$ 4 stories).
\end{minipage}
\end{table}

\paragraph{Results.}
As shown in Table~\ref{tab:user_study}, EntityStory achieves the highest mean
scores for visual quality (3.31), character consistency (3.44), text--image
alignment (3.36), and entity completeness (3.53), outperforming the strongest
baselines by 0.65, 0.55, 0.70, and 0.76, respectively. Friedman tests reveal
significant differences among the five methods across all criteria
($p<0.001$), with large effect sizes (Kendall's $W=0.696$--$0.794$).
Pairwise Wilcoxon tests with Holm correction further confirm that EntityStory
receives significantly higher ratings than all baselines
($p_{\mathrm{Holm}}<0.002$). EntityStory is also preferred in 43 of 64
story-level decisions (67.2\%), compared with 15 for SDXL and 6 for
Playground v2.5.

\section{Conclusion}

This paper presents EntityStory, an entity-memory-guided framework for
scene-dependent entity consistency in story visualization. EntityStory combines
structured entity memory, a scene-entity matrix, and entity-aware verification
to preserve characters, objects, and their evolving states across scenes. By
explicitly modeling which entities should appear in each scene, the framework
supports proactive consistency control during generation and targeted correction
after verification. Quantitative and qualitative results demonstrate that this
combination is particularly effective for supporting characters and recurring
objects, which are frequently omitted by existing methods. Experiments show
improvements in entity consistency, object presence, entity completeness, and
text--image alignment over representative baselines. The framework remains
sensitive to memory and verification errors and incurs additional refinement
costs. Future work will improve memory updating, attribute-level verification,
and refinement efficiency for longer and temporally coherent stories.

\appendix

\section{Additional Method Details}
\label{sec:additional_method}

This section provides additional details of the EntityStory inference
procedure and clarifies the responsibility boundary of each agent. The complete
prompt templates used by these agents are provided in
Section~\ref{sec:agent_prompts}.

\subsection{Overall Pipeline}
\label{sec:overall_pipeline}

Given a complete story, EntityStory first invokes the \textbf{Entity Memory
Architect} to construct a Structured Entity Memory. The memory establishes
canonical representations for recurring characters and objects, records their
relations and scene-dependent states, and associates each scene with its
required entities through a scene--entity matrix.

For each target scene, the \textbf{MLLM Orchestrator} retrieves the
scene-relevant memory and combines it with the textual instruction, optional
reference images, spatial constraints, generation constraints, and visual-style
configuration. The resolved scene specification is converted into a
self-contained scene description and passed to the \textbf{Prompt Engineer}.
The Prompt Engineer constructs a natural-language generation prompt, which is
adapted and executed by the \textbf{Tool Adapter} using the configured
text-to-image model.

The resulting image is evaluated by the \textbf{Entity Consistency Verifier}
against the resolved scene specification and the authoritative generation
prompt. If all verification aspects pass, the image is accepted immediately.
Otherwise, the verifier identifies the failed requirements and returns a set
of corrective operations. The Orchestrator prioritizes these operations, the
Prompt Engineer converts them into a consolidated editing or regeneration
instruction, and the Tool Adapter executes the corresponding refinement. This
verification--refinement cycle continues until the candidate passes or the
maximum number of refinement rounds is reached.

\subsection{Entity Memory Architect}
\label{sec:memory_architect_details}

The Entity Memory Architect receives the complete story rather than processing
each scene independently. It first identifies recurring main characters,
supporting characters, and story-relevant objects, and assigns each entity a
canonical name and a concise visual identity. It then divides the story into
visually coherent scenes, where each scene represents a meaningful moment that
can be depicted in a single image.

The agent produces a Structured Entity Memory containing six components:
scene structures, main-character cards, supporting-character cards, object
cards, entity relations, and a scene--entity matrix. Entity cards record
persistent identity information, such as entity category, appearance,
clothing, role, and distinctive visual cues. Scene structures describe the
location, time, main event, and visual focus of each scene. Entity relations
represent visually relevant relationships or interactions, while the
scene--entity matrix specifies the entities visible in each scene, their
current actions or states, their spatial arrangement, and the information that
must remain consistent across scenes.

The generated JSON is parsed into typed memory components and validated before
being used by the remaining agents. The validation procedure requires at least
one scene and one scene--entity matrix entry, checks that every scene has a
corresponding matrix entry, and rejects references to entities without
canonical entity cards. This prevents incomplete or structurally inconsistent
memory from silently entering the generation pipeline.

\subsection{MLLM Orchestrator}
\label{sec:orchestrator_details}

The MLLM Orchestrator coordinates scene-level generation, verification, and
refinement. For a target scene, it retrieves only the relevant entity cards,
entity actions, environmental information, spatial layout, and consistency
constraints from the Structured Entity Memory. It also normalizes the
multimodal user input, including the textual instruction, optional source or
reference images, spatial constraints, and generation settings.

These inputs are combined into a resolved scene specification. Explicit user
instructions are retained as accepted scene-level overrides, while canonical
entity identities and memory-defined consistency requirements are added as
preservation constraints. The resolved specification is then converted into a
coherent descriptive context for prompt construction. This separation prevents
the Prompt Engineer from receiving the complete story memory when only a small
subset is relevant to the current scene.

During refinement, the Orchestrator receives the verifier's unordered
correction operations. The MLLM assigns a priority and execution order without
changing the action, target, or requested correction of each operation.
Operations omitted by the generated plan are appended automatically, ensuring
that verifier-required corrections cannot be discarded. When an image editor
is available, the ordered operations are consolidated into one refinement
request for the current round. When editing is unavailable, the Orchestrator
constructs a full-scene regeneration plan containing all reported failures and
preservation requirements.

\subsection{Prompt Engineer}
\label{sec:prompt_engineer_details}

The Prompt Engineer translates the resolved natural-language scene context into
tool-consumable instructions. For initial generation, it produces one
self-contained text-to-image prompt containing every required character and
object, their canonical visual identities, current actions and states, relevant
spatial relations, the scene environment, and the requested visual style.

For editing-based refinement, the Prompt Engineer receives the authoritative
scene description, the initial generation prompt, the ordered correction
operations, and the verifier feedback. It combines all corrections for the
current round into one image-editing instruction. The instruction identifies
the targets and their locations, states which already-correct regions or
attributes must be preserved, and avoids introducing duplicated entities or
unrequested changes.

For regeneration-based refinement, the Prompt Engineer rewrites the complete
generation prompt rather than producing a localized editing command. The
revised prompt preserves correct entities and relations, explicitly addresses
every reported failure, and remains a complete description that can be
processed independently by the text-to-image model. Thus, editing instructions
and regeneration prompts are generated through separate templates because they
serve different tool semantics.

\subsection{Tool Adapter}
\label{sec:tool_adapter_details}

The Tool Adapter is a policy-based agent that maps the capability requested by
the Orchestrator to an available tool and converts the prompt and auxiliary
inputs into the tool-specific input schema. Initial scene construction is
routed to the configured text-to-image model. When image editing is available,
localized correction operations are routed to the configured editing model;
otherwise, the operation falls back to full-scene regeneration. The reported
EntityStory configuration uses Playground v2.5 for initial generation and
Qwen-Image-Edit-Plus for refinement.

For text-to-image generation, the Tool Adapter assembles the positive prompt,
negative prompt, resolution, random seed, and other generation constraints. It
checks the prompt using the tokenizer associated with the selected generation
model. If the prompt exceeds the safe input budget, an LLM-based compression
policy shortens it while preserving required entity names and visual
constraints. The compressed prompt is validated again, and a deterministic
tokenizer-aware trimming procedure is used if compression fails. Generation is
rejected if required entity names cannot be retained within the supported
budget.

For image editing, the Tool Adapter provides the current candidate image, the
consolidated editing instruction, and an optional user-provided reference image.
It also applies an explicit input-length guard because the editing API does not
expose its tokenizer locally. The Tool Adapter therefore performs constrained
routing and input adaptation; it does not use an MLLM to autonomously search
for or select an unspecified tool.

\subsection{Entity Consistency Verifier}
\label{sec:verifier_details}

The Entity Consistency Verifier is an MLLM-based visual evaluator that
receives the candidate image, resolved scene specification, authoritative
prompt, normalized user input, and visual-style configuration. It evaluates
eight aspects: \textbf{main- and supporting-character consistency},
\textbf{object presence}, \textbf{entity completeness},
\textbf{action and state consistency},
\textbf{spatial-relation consistency},
\textbf{image--text alignment}, and
\textbf{overall visual quality}. A candidate passes only when the overall
decision and all eight aspect-level decisions are positive.

For a failed candidate, the verifier returns unordered corrective operations.
Each specifies an action (\texttt{add}, \texttt{remove}, \texttt{modify},
\texttt{replace}, or \texttt{regenerate}), target, reason, instruction,
location, and content to preserve. The verifier identifies the required
corrections; the Orchestrator orders them, and the Tool Adapter selects the
tool. If no valid operation is returned, the system inserts a full-scene
regeneration operation, preventing malformed output from being treated as
acceptance.

\subsection{Refinement and Stopping Strategy}
\label{sec:refinement_strategy}

EntityStory permits at most two refinement rounds. An initial candidate that
passes is accepted immediately. Otherwise, the Orchestrator consolidates the
required operations into one editing request per round. This reduces repeated
modifications and allows related corrections, such as adding an object and
placing it in the correct character's hand, to be executed together. Each
edited candidate is re-evaluated against the same scene specification.

The process ends when all eight aspects pass or the two-round budget is
exhausted. In the latter case, the final candidate is retained as the scene
output and recorded with a stopped status. This uniform limit bounds inference
cost and avoids indefinite cycles across evaluated scenes.

\section{Evaluation Details}
\label{sec:evaluation_details}

\subsection{Dataset and Scene Selection}
\label{sec:dataset_selection}

The evaluation uses the 100 open-domain source stories in the DreamStory
DS-500 benchmark. Following the fixed dataset ordering, the first 80 stories
are selected before image generation or evaluation. This fixed 80-story subset
is used by EntityStory and every baseline, and its selection is independent of
all generation and evaluation results.

For each of the 80 selected stories, at most eight scenes are retained in their
original narrative order. All available scenes are included when a story
contains fewer than eight scenes. Applying this rule to the fixed subset yields
498 target scenes. Every method is expected to generate one
\(1024 \times 1024\) image for each target scene.

To control for prompt differences, the Prompt Engineer constructs one fixed,
self-contained prompt for each target scene. The same 498 prompts are supplied
to SDXL, Playground v2.5, ConsiStory, DreamStory, and EntityStory. Only
model-specific input formatting is adapted; the semantic content is unchanged.
The same scene descriptions and required-entity annotations are used to evaluate
all methods. All final EntityStory candidates are retained, including those that
do not pass verification within the two-round refinement budget. If a method
fails to produce an output image, that unavailable output is recorded and
excluded rather than assigned a score of zero.

\subsection{Automatic Metrics}
\label{sec:automatic_metrics}

Six metrics evaluate complementary properties of the generated stories:
text--image alignment, main-character consistency, supporting-character
consistency, object presence, entity completeness, and aesthetic quality. All
examples below use simplified, illustrative values rather than experimental
samples.

\paragraph{CLIP text--image alignment.}
CLIP-T measures whether a generated image represents its scene description.
Let \(I_i\) be the generated image for scene \(i\), and let \(T_i\) be its
description. Image and text embeddings are extracted with CLIP ViT-B/16. The
scene-level score is their cosine similarity:
\begin{equation}
\operatorname{CLIP\text{-}T}_i =
\frac{f_{\mathrm{img}}(I_i)^\top f_{\mathrm{text}}(T_i)}
{\lVert f_{\mathrm{img}}(I_i)\rVert_2
 \lVert f_{\mathrm{text}}(T_i)\rVert_2}.
\end{equation}
A higher value indicates stronger global semantic alignment. However, CLIP-T
does not guarantee that every required entity is present.

\paragraph{Example.}
Consider a simplified two-dimensional case in which the normalized image
embedding is \((0.8,0.6)\) and the normalized text embedding is \((0.6,0.8)\).
The score is
\begin{equation}
\operatorname{CLIP\text{-}T}_i
=(0.8\times0.6)+(0.6\times0.8)=0.96.
\end{equation}
An unrelated image with a cosine similarity of \(0.42\) has substantially
weaker alignment with the same description. The actual evaluation uses the
full CLIP ViT-B/16 embedding vectors.

\paragraph{Main-character DreamSim consistency.}
Main-DS measures the cross-scene visual consistency of recurring main
characters. GroundingDINO first localizes each required character. The matched
bounding box is expanded by 10\%, clipped to the image boundaries, and used to
extract an entity crop. For entity \(e\), let \(P_e\) contain every scene pair
in which \(e\) is required and both method outputs are available. Its
consistency score is
\begin{equation}
\operatorname{DS}(e)=
\frac{1}{|P_e|}
\sum_{(i,j)\in P_e}
\left(1-d_{\mathrm{DreamSim}}(I_i^e,I_j^e)\right),
\end{equation}
where \(I_i^e\) and \(I_j^e\) are the crops of \(e\). If the two output images
are available but the required character is not detected in either image, that
pair receives zero. Main-DS averages the entity-level scores of main characters
within each story before macro-averaging across stories.

\paragraph{Main-DS example.}
Suppose one main character is required in Scenes 1, 2, and 3. The three pairs
are \((1,2)\), \((1,3)\), and \((2,3)\). If their DreamSim distances are
\(0.18\), \(0.22\), and \(0.30\), the corresponding similarities are \(0.82\),
\(0.78\), and \(0.70\). Therefore,
\begin{equation}
\operatorname{DS}(e)
=\frac{0.82+0.78+0.70}{3}=0.767.
\end{equation}
If this is the only eligible main character in the story, its story-level
Main-DS is also \(0.767\).

\paragraph{Supporting-character DreamSim consistency.}
Supp-DS applies the same detection, cropping, pairing, and DreamSim procedure
to supporting characters. It is reported separately because supporting
characters often disappear for several scenes and are more easily omitted or
visually altered when they return.

\paragraph{Supp-DS example.}
Suppose a supporting character is required in Scenes 1, 2, and 4. The character
is detected in Scenes 1 and 2, and their DreamSim distance is \(0.20\), giving a
similarity of \(0.80\). If the character is missing from Scene 4, pairs
\((1,4)\) and \((2,4)\) receive zero. Thus,
\begin{equation}
\operatorname{DS}(e)
=\frac{0.80+0+0}{3}=0.267.
\end{equation}
The reduction reflects the omission of a required recurring character rather
than rewarding only the one successful pair.

\paragraph{Object Presence.}
Obj-P measures whether the objects required by the scene--entity matrix appear
in the generated image. Let \(O_i^{\mathrm{req}}\) be the set of required
objects in scene \(i\). The score is
\begin{equation}
\operatorname{Obj\text{-}P}_i =
\frac{\sum_{e\in O_i^{\mathrm{req}}}
\mathbb{I}[e\text{ is detected in }I_i]}
{|O_i^{\mathrm{req}}|}.
\end{equation}
Scenes with no required objects are excluded because their denominator is zero.

\paragraph{Example.}
If a scene requires a night boat, a suitcase, and a letter, but only the boat
and suitcase are detected, then
\begin{equation}
\operatorname{Obj\text{-}P}_i=\frac{2}{3}=0.667.
\end{equation}
If another scene requires only a chair and the chair is detected, its Obj-P is
\(1/1=1.0\).

\paragraph{Entity Completeness.}
Entity-Comp extends presence evaluation to every required entity. Let
\(E_i^{\mathrm{req}}\) contain all required main characters, supporting
characters, and objects in scene \(i\). The score is
\begin{equation}
\operatorname{Entity\text{-}Comp}_i =
\frac{\sum_{e\in E_i^{\mathrm{req}}}
\mathbb{I}[e\text{ is detected in }I_i]}
{|E_i^{\mathrm{req}}|}.
\end{equation}
Unlike Obj-P, this metric evaluates whether the complete required cast and
object set is present.

\paragraph{Example.}
Suppose a scene requires five entities: two main characters, one supporting
character, a night boat, and a suitcase. If both main characters, the supporting
character, and the boat are detected, but the suitcase is missing, then
\begin{equation}
\operatorname{Entity\text{-}Comp}_i=\frac{4}{5}=0.80.
\end{equation}
For the same image, Obj-P is \(1/2=0.50\), because it considers only the two
required objects. This difference explains why both metrics are reported.

\paragraph{Aesthetic Score.}
AES estimates visual quality with the Improved Aesthetic Predictor. The
predictor applies a learned multilayer perceptron to normalized CLIP ViT-L/14
image features and returns one score per image. Higher values indicate greater
predicted visual appeal. AES complements the entity-oriented metrics because an
image can include all required entities while still containing artifacts or
having weak composition.

\paragraph{Example.}
If the predictor assigns \(6.8\), \(6.2\), and \(5.9\) to three scene images,
their mean aesthetic score is
\begin{equation}
\operatorname{AES}=\frac{6.8+6.2+5.9}{3}=6.30.
\end{equation}
This score measures predicted appearance quality; it does not establish whether
the required characters or objects are present.

\subsection{Entity Detection and Matching}
\label{sec:entity_detection}

GroundingDINO determines character and object presence. Each required entity is
queried separately so that detection follows the scene-specific annotations
rather than a fixed generic category list. A box threshold of \(0.30\) and a
text threshold of \(0.25\) are used for all methods.

Different queries can return overlapping boxes for the same visual region.
Detections with an intersection over union of at least \(0.70\) are grouped:
\begin{equation}
\operatorname{IoU}(b_a,b_b)=
\frac{|b_a\cap b_b|}{|b_a\cup b_b|}.
\end{equation}
One-to-one matching is then performed between required entities and detection
groups. A group assigned to one entity cannot satisfy another entity.

\paragraph{Example.}
Suppose a scene requires Eveline and Frank, but its generated image contains
only one person. The same person may respond to both text queries. If the two
detections have IoU \(0.82\), they are grouped because \(0.82\geq0.70\). The
single group can match at most one required character, so the image receives
credit for one detected character rather than two. If the scene requires those
two characters and one boat, and the boat is also detected, its Entity-Comp is
\(2/3\), not \(3/3\).

For Main-DS and Supp-DS, a matched character box is expanded by 10\% before
cropping. For example, a box of width 200 and height 300 pixels is expanded to
approximately 220 by 330 pixels around the same center, subject to clipping at
the image boundary. This retains appearance cues such as hair, clothing, and
accessories while keeping the crop focused on the target character.

\subsection{Statistical Analysis}
\label{sec:statistical_analysis}

The story is the primary aggregation unit because scenes from the same narrative
are not statistically independent. For CLIP-T, Obj-P, Entity-Comp, and AES,
eligible scene-level scores are first averaged within each story. The final
score is the macro-average of the story-level means:
\begin{equation}
\overline{m}=
\frac{1}{|\mathcal{S}_m|}
\sum_{s\in\mathcal{S}_m}
\left(
\frac{1}{|I_{s,m}|}\sum_{i\in I_{s,m}}m_i
\right),
\end{equation}
where \(\mathcal{S}_m\) is the set of stories eligible for metric \(m\), and
\(I_{s,m}\) contains the eligible scenes of story \(s\). For Obj-P, only scenes
with at least one required object are eligible.

For Main-DS and Supp-DS, pairwise similarities are first averaged for each
entity. Entity-level scores are then averaged across entities of the relevant
role within each story, followed by macro-averaging across stories. This
hierarchy prevents long stories and frequently recurring characters from
dominating the result.

\paragraph{Aggregation example.}
Suppose Story A has two eligible CLIP-T scores, \(0.30\) and \(0.34\), while
Story B has four scores, \(0.28\), \(0.31\), \(0.33\), and \(0.36\). Their
story-level means are
\begin{equation}
m_A=\frac{0.30+0.34}{2}=0.32,\qquad
\end{equation}
\begin{equation}
m_B=\frac{0.28+0.31+0.33+0.36}{4}=0.32.
\end{equation}
The final macro-average is \((0.32+0.32)/2=0.32\). Each story therefore
contributes equally despite containing a different number of eligible scenes.

The experiment uses one fixed-seed output for each available method--scene pair.
Accordingly, the reported values describe performance across the selected
stories, not variability across repeated random seeds. No scene is removed
because of a low metric score or a failed EntityStory verification decision.

\section{Structured Entity Memory}
\label{sec:structured_entity_memory}

The Structured Entity Memory represents both the information that should remain
stable throughout a story and the information that changes across scenes. It
contains four components: \textbf{entity cards}, \textbf{entity relations},
\textbf{scene structures}, and a \textbf{scene--entity matrix}. Entity cards
record persistent identity information, whereas the scene--entity matrix records
scene-dependent entity presence, appearance, action, state, and spatial
relations. This separation prevents temporary scene conditions from being
incorrectly treated as permanent entity attributes.

\subsection{Memory Schema}
\label{sec:memory_schema}

Table~\ref{tab:memory_schema} summarizes the major components of the Structured
Entity Memory. Each entity is assigned a canonical identifier that is shared
across all components. Aliases and referring expressions are mapped to this
identifier so that different textual mentions of the same entity are not stored
as separate entities.

\begin{table*}[t]
\centering
\small
\setlength{\tabcolsep}{5pt}
\begin{tabular}{p{0.17\linewidth}p{0.23\linewidth}p{0.49\linewidth}}
\hline
\textbf{Component} & \textbf{Representative fields} & \textbf{Purpose} \\
\hline

Entity cards &
Entity identifier, name, aliases, entity type, narrative role, persistent visual
attributes &
Represent the stable identity of each main character, supporting character, or
recurring object. Persistent attributes may include age group, facial features,
hair, clothing cues, material, shape, or other identity-defining properties. \\

Entity relations &
Subject, relation, object, scope &
Record relations between canonical entities. A relation may be persistent across
the story or restricted to a particular scene, depending on whether it changes
during the narrative. \\

Scene structures &
Scene identifier, source description, setting, time, visual summary &
Organize the story into ordered visual scenes and record the global environment
and event represented by each scene. \\

Scene--entity matrix &
Scene identifier, required entity identifiers, scene-specific appearance,
action, state, location, and relations &
Specify which entities should appear in each scene and how they should be
depicted. This component provides the scene-relevant constraints retrieved
during prompt construction and verification. \\

\hline
\end{tabular}
\caption{Major components of the Structured Entity Memory. Exact field names
follow the released JSON representation.}
\label{tab:memory_schema}
\end{table*}

The distinction between persistent and scene-dependent information is essential.
For example, a character's facial identity and characteristic hairstyle belong
to the entity card because they should remain recognizable across scenes. In
contrast, ``holding a letter,'' ``wearing a wet coat,'' or ``standing beside a
boat'' belongs to the corresponding scene entry because these conditions apply
only at a particular narrative moment.

The scene--entity matrix can be expressed as

\begin{equation}
\mathbf{M}_{s,e} =
\begin{cases}
\mathcal{A}_{s,e}, & \text{if entity } e \text{ is required in scene } s,\\
\varnothing, & \text{otherwise},
\end{cases}
\end{equation}

where $\mathcal{A}_{s,e}$ contains the scene-dependent requirements for entity
$e$, including its appearance, action, state, location, and relations. The
matrix is therefore richer than a binary presence table: it identifies both
whether an entity should appear and how it should be represented in that scene.

During scene processing, the Orchestrator retrieves the scene structure, all
non-empty entries $\mathbf{M}_{s,e}$, the corresponding entity cards, and the
relations relevant to the target scene. Information about entities absent from
the scene is not included unless it is needed to interpret an explicit
relation or user instruction.

\subsection{Memory Construction Example}
\label{sec:memory_example}

This example presents the complete Structured Entity Memory constructed for an
eight-scene story involving Lockwood, Felice Zavalla, Chino Zavalla, a concealed
gold shipment, and a nighttime confrontation. Rather than replacing the actual
schema with a shortened illustrative representation, Listings
\ref{lst:memory-scene-structure}--\ref{lst:memory-scene-entity-matrix} expose all
six memory components using the exact generated fields and values.

\paragraph{1. Scene structures.}
The Entity Memory Architect first decomposes the complete narrative into eight
ordered scenes. Each entry provides a self-contained description together with
its location, time, main event, and visual focus. The \texttt{main\_event}
captures what happens narratively, while \texttt{visual\_focus} identifies the
evidence that should be visually emphasized. For example, S4 describes Chino's
departure with the mail-bag, and S7 describes the later confrontation under
contrasting shadow and moonlight.

\begin{lstlisting}[
    style=jsonstyle,
    caption={Component 1: complete scene structures for S1--S8.},
    label={lst:memory-scene-structure}
]
{
  "scene_structure": [
    {
      "scene_id": "S1",
      "title": "Lockwood on the Porch",
      "description": "Young man Lockwood, the mine superintendent wearing mud-stained boots, sits in a tilted chair on the back porch of the mine office, smoking a wooden smoking pipe. He looks out over the railing at the purple-black mountains and pale blue night mist in the fading twilight. The scene focuses on his relaxed posture and the remote, isolated mountain environment.",
      "location": "Back porch of the mine office",
      "time": "Early evening, fading twilight",
      "main_event": "Lockwood relaxes and smokes his pipe while contemplating the evening and Felice.",
      "visual_focus": "Lockwood's relaxed posture and the remote mountain environment."
    },
    {
      "scene_id": "S2",
      "title": "Meeting Felice on the Trail",
      "description": "Young woman Felice Zavalla, tall and slender with black hair and green eyes, stands beside the head of a horse on a dirt road at night. Young man Lockwood, the mine superintendent, sits on the horse, looking down at her as they meet near the chaparral. The visual focus is on their close proximity and the dim light coming from a distant cabin.",
      "location": "Dirt road near Chino's cabin",
      "time": "Night",
      "main_event": "Lockwood and Felice meet secretly on the trail.",
      "visual_focus": "Their close proximity and the dim cabin light."
    },
    {
      "scene_id": "S3",
      "title": "Lockwood's Injury",
      "description": "Young man Lockwood, the mine superintendent, lies on an old lounge in the middle room of the mine office with his foot wrapped in bandages. Man Chino Zavalla, the mine shift-boss wearing a cap, stands at the threshold of the closed door, looking politely concerned. The visual focus is on Lockwood's injured foot and the dimly lit interior of the office.",
      "location": "Middle room of the mine office",
      "time": "Late Saturday afternoon",
      "main_event": "Lockwood fakes an injury to avoid escorting the gold brick.",
      "visual_focus": "Lockwood's bandaged foot and the dimly lit office interior."
    },
    {
      "scene_id": "S4",
      "title": "Chino's Departure",
      "description": "Man Chino Zavalla, the mine shift-boss, stands at the office door at night with a fabric mail-bag strapped across his shoulders and a revolver visible in his trousers pocket. Young man Lockwood, the mine superintendent, sits inside the office, watching him leave. The visual focus is on the heavy mail-bag containing the gold brick and Chino's reassuring gesture.",
      "location": "Office doorway",
      "time": "Night",
      "main_event": "Chino departs alone with the gold brick in the mail-bag.",
      "visual_focus": "The heavy mail-bag and Chino's reassuring gesture."
    },
    {
      "scene_id": "S5",
      "title": "The Telegram",
      "description": "Young man Lockwood, the mine superintendent, leans over his desk in the dimly lit office, reading a telegraph key with a tense, rigid posture. His fists are clenched, and a revolver is half-pulled from a desk drawer. The visual focus is on his alarmed expression and the telegraph equipment warning of the impending hold-up.",
      "location": "Mine office interior",
      "time": "Night",
      "main_event": "Lockwood receives a telegram warning of an ambush on the trail.",
      "visual_focus": "Lockwood's alarmed expression and the telegraph equipment."
    },
    {
      "scene_id": "S6",
      "title": "The Night Ride",
      "description": "Young man Lockwood, the mine superintendent, rides a horse at top speed through a dark redwood forest trail at night. He leans forward, gripping the reins and a quirt, with his face showing intense determination and pain. The visual focus is on the dynamic motion of the horse and the impenetrable black shadows of the towering trees.",
      "location": "Redwood forest trail",
      "time": "Night",
      "main_event": "Lockwood rides furiously through the dark forest to warn Chino.",
      "visual_focus": "The dynamic motion of the horse and the dark forest shadows."
    },
    {
      "scene_id": "S7",
      "title": "The Confrontation",
      "description": "Young man Lockwood, the mine superintendent, sits on his horse in the shadows of the trail, aiming his revolver at a blurred figure in the moonlight. Man Chino Zavalla, the mine shift-boss, is on his horse in the gray moonlight, raising his hands in a wail of agony. The visual focus is on the tense standoff and the contrast between the dark shadows and the pale moonlight.",
      "location": "Mountain trail",
      "time": "Night",
      "main_event": "Lockwood mistakenly shoots Chino, thinking he is the Reno Kid.",
      "visual_focus": "The tense standoff and the contrast between shadows and moonlight."
    },
    {
      "scene_id": "S8",
      "title": "The Revelation",
      "description": "Young woman Felice Zavalla, tall and slender with black hair, stands inside a dimly lit cabin, reaching out toward young man Lockwood, the mine superintendent. Lockwood stands near the door, looking at her with an expression of loathing and realization, while man Chino Zavalla lies unconscious on a bed in the background. The visual focus is on Felice's deceitful expression and Lockwood's sudden emotional withdrawal.",
      "location": "Interior of Chino's cabin",
      "time": "Night",
      "main_event": "Felice reveals her true nature, and Lockwood realizes his folly.",
      "visual_focus": "Felice's deceitful expression and Lockwood's emotional withdrawal."
    }
  ]
}
\end{lstlisting}

\paragraph{2. Main-character cards.}
Repeated references to the principal characters are consolidated under the
canonical names Lockwood, Felice Zavalla, and Chino Zavalla. Their cards contain
only the persistent descriptions available in the generated memory. Actions,
locations, poses, and temporary emotional states are deliberately excluded
because they vary across scenes.

\begin{lstlisting}[
    style=jsonstyle,
    caption={Component 2: complete main-character cards.},
    label={lst:memory-main-character-cards}
]
{
  "entity_cards": {
    "main_characters": [
      {
        "name": "Lockwood",
        "description": "Young man, mine superintendent, wearing mud-stained boots and a belt, with white hands."
      },
      {
        "name": "Felice Zavalla",
        "description": "Young woman, tall and slender, with black hair and green eyes, of Mexican-Spanish descent."
      },
      {
        "name": "Chino Zavalla",
        "description": "Man, mine shift-boss, wearing a cap and work clothes, of Mexican-Spanish descent."
      }
    ]
  }
}
\end{lstlisting}

\paragraph{3. Supporting-character cards.}
Supporting characters use the same card structure but are stored in a separate
list according to narrative role. The Doctor is retained in the story-level
memory even though the Doctor is not visually required in any of S1--S8.
Consequently, the Doctor appears in this listing but the
\texttt{supporting\_characters} list remains empty in every scene--entity
entry. This is an important distinction: extraction into memory does not imply
mandatory appearance in a generated scene.

\begin{lstlisting}[
    style=jsonstyle,
    caption={Component 3: complete supporting-character cards.},
    label={lst:memory-supporting-character-cards}
]
{
  "entity_cards": {
    "supporting_characters": [
      {
        "name": "Doctor",
        "description": "Man, medical practitioner, wearing nightclothes."
      }
    ]
  }
}
\end{lstlisting}

\paragraph{4. Object cards.}
Story-relevant objects are assigned their own canonical names and descriptions.
The cards record stable visual or functional information, such as the
rough-edged form of the gold brick and the transport function of the mail-bag.
Temporary states---for example, the revolver being tucked into Chino's pocket
in S4 or half-pulled from a drawer in S5---are represented later in the
scene--entity matrix.

\begin{lstlisting}[
    style=jsonstyle,
    caption={Component 4: complete object cards.},
    label={lst:memory-object-cards}
]
{
  "entity_cards": {
    "objects": [
      {
        "name": "Smoking pipe",
        "description": "Wooden smoking pipe, used by Lockwood for smoking tobacco."
      },
      {
        "name": "Gold brick",
        "description": "Dun-colored rough-edged rectangular metal ingot, representing mined gold."
      },
      {
        "name": "Mail-bag",
        "description": "Fabric or leather shoulder bag, used to transport the gold brick."
      },
      {
        "name": "Revolver",
        "description": "Handheld firearm, carried in a belt or pocket for protection."
      },
      {
        "name": "Horse",
        "description": "Riding animal, used for transportation on the mountain trails."
      }
    ]
  }
}
\end{lstlisting}

\paragraph{5. Entity relations.}
Each relation links a \texttt{source} and \texttt{target} using a compact
\texttt{relation} label and a fuller narrative description. The description is
necessary when the relation changes over time. For example, the Lockwood--Felice
entry states that his attitude changes after he recognizes her deception,
whereas the Felice--Chino relation records their marriage and the Chino--mail-bag
relation records object possession relevant to the gold shipment.

\begin{lstlisting}[
    style=jsonstyle,
    caption={Component 5: complete entity relations.},
    label={lst:memory-entity-relations}
]
{
  "entity_relations": [
    {
      "source": "Lockwood",
      "target": "Felice Zavalla",
      "relation": "loathes",
      "description": "Lockwood initially desires Felice but ultimately loathes her after realizing her deceitful nature."
    },
    {
      "source": "Lockwood",
      "target": "Chino Zavalla",
      "relation": "employer of",
      "description": "Lockwood is the mine superintendent and Chino's employer."
    },
    {
      "source": "Felice Zavalla",
      "target": "Chino Zavalla",
      "relation": "wife of",
      "description": "Felice is married to Chino."
    },
    {
      "source": "Chino Zavalla",
      "target": "Mail-bag",
      "relation": "carries",
      "description": "Chino carries the mail-bag containing the gold brick."
    },
    {
      "source": "Lockwood",
      "target": "Revolver",
      "relation": "carries",
      "description": "Lockwood carries a revolver for protection and uses it during the confrontation."
    }
  ]
}
\end{lstlisting}

\paragraph{6. Scene--entity matrix.}
The final component grounds the story-level memory in individual target scenes.
For every scene, separate character and object lists define the required
visible entities; \texttt{entity\_\allowbreak actions} records their current
actions or states; \texttt{spatial\_\allowbreak layout} defines the composition;
and \texttt{must\_keep\_\allowbreak consistent} identifies the entities whose visual identities
must be preserved. Empty lists are meaningful. For example, S8 contains three
main characters but no required supporting character or object.

\begin{lstlisting}[
    style=jsonstyle,
    caption={Component 6: complete scene--entity matrix for S1--S8.},
    label={lst:memory-scene-entity-matrix}
]
{
  "scene_entity_matrix": {
    "S1": {
      "main_characters": [
        "Lockwood"
      ],
      "supporting_characters": [],
      "objects": [
        "Smoking pipe"
      ],
      "entity_actions": {
        "Lockwood": "sitting in a tilted chair, smoking",
        "Smoking pipe": "being smoked, emitting blue smoke"
      },
      "spatial_layout": "Lockwood is on the back porch, looking out over the railing at the mountains.",
      "must_keep_consistent": [
        "Lockwood",
        "Smoking pipe"
      ]
    },
    "S2": {
      "main_characters": [
        "Lockwood",
        "Felice Zavalla"
      ],
      "supporting_characters": [],
      "objects": [
        "Horse"
      ],
      "entity_actions": {
        "Lockwood": "sitting on the horse",
        "Felice Zavalla": "standing beside the horse's head",
        "Horse": "standing still on the road"
      },
      "spatial_layout": "Felice is on the ground next to the horse, Lockwood is mounted on the horse.",
      "must_keep_consistent": [
        "Lockwood",
        "Felice Zavalla",
        "Horse"
      ]
    },
    "S3": {
      "main_characters": [
        "Lockwood",
        "Chino Zavalla"
      ],
      "supporting_characters": [],
      "objects": [],
      "entity_actions": {
        "Lockwood": "lying on an old lounge with a bandaged foot",
        "Chino Zavalla": "standing at the threshold of the door"
      },
      "spatial_layout": "Lockwood is on the lounge in the center of the room, Chino is at the door.",
      "must_keep_consistent": [
        "Lockwood",
        "Chino Zavalla"
      ]
    },
    "S4": {
      "main_characters": [
        "Lockwood",
        "Chino Zavalla"
      ],
      "supporting_characters": [],
      "objects": [
        "Mail-bag",
        "Revolver"
      ],
      "entity_actions": {
        "Lockwood": "sitting inside the office, watching",
        "Chino Zavalla": "standing at the door, tapping his pistol",
        "Mail-bag": "strapped across Chino's shoulders",
        "Revolver": "tucked in Chino's pocket"
      },
      "spatial_layout": "Chino is at the doorway, Lockwood is inside the room.",
      "must_keep_consistent": [
        "Lockwood",
        "Chino Zavalla",
        "Mail-bag",
        "Revolver"
      ]
    },
    "S5": {
      "main_characters": [
        "Lockwood"
      ],
      "supporting_characters": [],
      "objects": [
        "Revolver"
      ],
      "entity_actions": {
        "Lockwood": "leaning over the desk, reading the telegraph key, tense",
        "Revolver": "half-pulled from the desk drawer"
      },
      "spatial_layout": "Lockwood is at the desk, the revolver is in the drawer beside him.",
      "must_keep_consistent": [
        "Lockwood",
        "Revolver"
      ]
    },
    "S6": {
      "main_characters": [
        "Lockwood"
      ],
      "supporting_characters": [],
      "objects": [
        "Horse"
      ],
      "entity_actions": {
        "Lockwood": "riding at top speed, leaning forward",
        "Horse": "galloping through the dark forest"
      },
      "spatial_layout": "Lockwood is mounted on the horse, moving along the forest trail.",
      "must_keep_consistent": [
        "Lockwood",
        "Horse"
      ]
    },
    "S7": {
      "main_characters": [
        "Lockwood",
        "Chino Zavalla"
      ],
      "supporting_characters": [],
      "objects": [
        "Revolver",
        "Horse"
      ],
      "entity_actions": {
        "Lockwood": "sitting on his horse, aiming his revolver",
        "Chino Zavalla": "sitting on his horse, raising his hands in agony",
        "Revolver": "aimed at Chino",
        "Horse": "standing still on the trail"
      },
      "spatial_layout": "Lockwood is in the shadows, aiming across the trail at Chino, who is in the moonlight.",
      "must_keep_consistent": [
        "Lockwood",
        "Chino Zavalla",
        "Revolver",
        "Horse"
      ]
    },
    "S8": {
      "main_characters": [
        "Lockwood",
        "Felice Zavalla",
        "Chino Zavalla"
      ],
      "supporting_characters": [],
      "objects": [],
      "entity_actions": {
        "Lockwood": "standing near the door, looking with loathing",
        "Felice Zavalla": "standing in the cabin, reaching out",
        "Chino Zavalla": "lying unconscious on the bed"
      },
      "spatial_layout": "Felice is in the center reaching toward Lockwood at the door, Chino is on the bed in the background.",
      "must_keep_consistent": [
        "Lockwood",
        "Felice Zavalla",
        "Chino Zavalla"
      ]
    }
  }
}
\end{lstlisting}

\paragraph{End-to-end retrieval example.}
For S4, the Orchestrator retrieves the S4 scene structure; the main-character
cards for Lockwood and Chino; the object cards for the mail-bag and revolver;
the relevant entity relations; and the complete S4 matrix entry. The matrix
then adds the temporary actions and layout: Chino stands in the doorway with
the mail-bag across his shoulders and the revolver in his pocket, while Lockwood
watches from inside the office. Felice, the Doctor, the smoking pipe, and the
horse remain stored at story level but are not retrieved as visible S4
entities. The same structured specification is used for prompt construction
and subsequent verification.

\section{Implementation Details}
\label{sec:implementation_details}

\subsection{Model and Hardware Configuration}
\label{sec:model_hardware_configuration}

Table~\ref{tab:entitystory_implementation} summarizes the principal
implementation settings. The five agents are implemented with
Qwen3.6-27B using task-specific instructions and predefined JSON schemas.
Playground v2.5 serves as the text-to-image model for initial generation and
full-scene regeneration, while Qwen-Image-Edit-Plus performs image editing.
Qwen3.6-27B is deployed on one 32~GB GPU for agent inference, whereas
Playground v2.5 is deployed on a separate 32~GB GPU for initial generation and
full-scene regeneration. The two local models are therefore not loaded on the
same GPU.
The Structured Entity Memory and all intermediate agent outputs are serialized
as JSON so that the retrieved entities, verification decisions, and refinement
operations can be traced for each scene.

\begin{table*}[t]
\centering
\small
\setlength{\tabcolsep}{4pt}
\begin{tabular}{p{0.24\linewidth}p{0.25\linewidth}p{0.40\linewidth}}
\toprule
\textbf{Component} & \textbf{Model or resource} & \textbf{Configuration} \\
\midrule
Agent backbone &
Qwen3.6-27B &
Task-specific system and user prompts with structured JSON outputs \\

Initial generation and regeneration &
Playground v2.5 &
\(1024\times1024\) resolution, 30 inference steps, guidance scale 3.0,
EDM-DPM scheduler, and fixed seed 42 \\

Image editing &
Qwen-Image-Edit-Plus &
Current image, consolidated editing instruction, and scene constraints as input \\

Agent-inference GPU &
One 32 GB GPU &
Qwen3.6-27B \\

Generation GPU &
One separate 32 GB GPU &
Playground v2.5 for initial generation and full-scene regeneration \\

Computing server &
24 virtual Intel Xeon Platinum 8260 CPU cores &
2.40 GHz; 124 GB system memory \\

Software environment &
Ubuntu 22.04 &
Python 3.12, CUDA 12.1, and PyTorch 2.3.0 \\
\bottomrule
\end{tabular}
\caption{Model, generation, and computing configuration used by EntityStory.}
\label{tab:entitystory_implementation}
\end{table*}

The local Playground pipeline uses half-precision weights on CUDA and loads the
complete Diffusers model, including its two text encoders, tokenizers, UNet,
VAE, and scheduler. Attention slicing is disabled for the reported runs.
Agent inference runs on the 32~GB GPU assigned to Qwen3.6-27B. Initial
generation and full-scene regeneration run on the other 32~GB GPU assigned to
Playground v2.5. This fixed allocation avoids loading the two largest local
components on the same device.

\subsection{Generation and Refinement Settings}
\label{sec:generation_refinement_settings}

Each method produces one image for each of the 498 target scenes. EntityStory
starts from the fixed scene-specific prompt produced by the Prompt Engineer and
generates one \(1024\times1024\) candidate with Playground v2.5. The random seed
is fixed to 42, and no best-of-\(N\) selection or manual image selection is
performed.

The initial candidate is evaluated by the Entity Consistency Verifier against
eight aspects: main-character consistency, supporting-character consistency,
object consistency, entity completeness, action and state correctness, spatial
consistency, text--image alignment, and overall visual quality. A candidate is
accepted immediately when every aspect passes. Otherwise, the verifier returns
structured correction operations. The Orchestrator removes redundant or
conflicting operations, orders the remaining operations by priority and
dependency, and consolidates them into a single refinement request for that
round.

Refinement uses image editing when the requested changes can be applied to the
current candidate. Full-scene regeneration is used when the scene requires
global reconstruction or when no valid editing operation is available. The
refined candidate is verified again against the same memory entry and scene
specification. At most two refinement rounds are permitted after initial
generation. If the candidate still fails after the second round, the last
candidate is retained as the final output rather than being excluded from
evaluation. This stopping rule is applied uniformly across all evaluated
scenes.

\subsection{Baseline Configuration}
\label{sec:baseline_configuration}

EntityStory is compared with SDXL, Playground v2.5, ConsiStory, and DreamStory.
All methods receive the same fixed scene-specific semantic prompt. Any
model-specific preprocessing changes only the required input structure and
does not add, remove, or rewrite scene content. One output is retained for each
available method--scene pair, and seed 42 is used whenever the implementation
supports explicit seed control.

\begin{table*}[t]
\centering
\small
\setlength{\tabcolsep}{4pt}
\begin{tabular}{p{0.16\linewidth}p{0.22\linewidth}p{0.26\linewidth}p{0.25\linewidth}}
\toprule
\textbf{Method} & \textbf{Method type} & \textbf{Input protocol} &
\textbf{Inference protocol} \\
\midrule
SDXL &
Independent text-to-image generation &
One fixed prompt per scene &
Official implementation and recommended inference settings; seed 42 \\

Playground v2.5 &
Independent text-to-image generation &
One fixed prompt per scene &
\(1024\times1024\), 30 steps, guidance scale 3.0, seed 42 \\

ConsiStory &
Training-free consistent generation &
The same ordered scene prompts, adapted to the official input format &
Official implementation and recommended inference settings; one image per
scene; seed 42 when supported \\

DreamStory &
Subject-driven story visualization &
The same ordered scene prompts, adapted to the official story input format &
Official implementation and recommended inference settings; one image per
scene; seed 42 when supported \\
\bottomrule
\end{tabular}
\caption{Controlled input and inference protocol for the four baselines.}
\label{tab:baseline_configuration}
\end{table*}

SDXL and Playground v2.5 generate scenes independently and therefore receive no
cross-scene reference images beyond what their official interfaces require.
ConsiStory and DreamStory retain their official consistency mechanisms. The
comparison consequently controls prompt semantics while preserving the
generation procedure characteristic of each baseline. Missing outputs caused
by an unsuccessful method run are recorded as unavailable and excluded
according to the evaluation protocol in
Section~\ref{sec:dataset_selection}; low-scoring but successfully generated
outputs are never removed.

\section{User Study Details}
\label{sec:user_study_details}

\subsection{Interface and Procedure}
\label{sec:user_study_interface}

The user study is conducted through a web-based interface. Sixteen participants
evaluate four complete stories containing 26 scenes. For each story, the
interface presents the scene descriptions together with the complete ordered
image sequence generated by each of five methods: SDXL, Playground v2.5,
ConsiStory, DreamStory, and EntityStory. The evaluation therefore covers
20 story--method sequences and 130 individual images.

Method identities are concealed behind anonymous labels. The story order and
the mapping between anonymous labels and methods are randomized independently
for each participant, while the scene order within each story remains fixed to
preserve the narrative. Participants examine each complete sequence before
providing four ratings on a five-point Likert scale. They then select the one
sequence they consider the best overall for that story. Each participant
therefore provides 20 sequence-level evaluations and four story-level
preference decisions. Across all participants, the study yields 64 preference
decisions.

Displaying a complete sequence rather than isolated images is necessary for
assessing cross-scene identity consistency. Displaying the corresponding scene
descriptions at the same time allows participants to distinguish a consistent
but semantically incorrect sequence from one that both preserves entities and
follows the narrative.

\subsection{Evaluation Criteria}
\label{sec:user_study_criteria}

Each sequence is rated from 1 (lowest) to 5 (highest) on the following four
criteria:

\begin{itemize}
    \item \textbf{Visual quality:} the perceptual quality of the images,
    including clarity, visual appeal, composition, and the absence of obvious
    generation or editing artifacts.

    \item \textbf{Character consistency:} the extent to which recurring main
    and supporting characters preserve recognizable identities and defining
    visual attributes across the sequence.

    \item \textbf{Text--image alignment:} the extent to which each image
    represents the corresponding scene description, including the described
    event, actions, setting, and interactions.

    \item \textbf{Entity completeness:} the extent to which each scene contains
    all required main characters, supporting characters, and objects, without
    omitting narratively necessary entities.
\end{itemize}

The criteria are intentionally separated. A sequence may have high visual
quality but omit a required object, or may preserve a character's appearance
while depicting the wrong action. After rating all five sequences for a story,
participants additionally make one overall preference selection. This
preference question captures their joint judgment rather than serving as a
fifth Likert-scale criterion.

\subsection{Statistical Results}
\label{sec:user_study_statistical_results}

Table~\ref{tab:user_study_results_supp} reports the mean ratings and overall
preference counts. EntityStory obtains the highest mean score on every
criterion: 3.31 for visual quality, 3.44 for character consistency, 3.36 for
text--image alignment, and 3.53 for entity completeness. Relative to the
strongest baseline for each criterion, the corresponding absolute improvements
are 0.65, 0.55, 0.70, and 0.76 points.

\begin{table*}[p]
\centering
\small
\setlength{\tabcolsep}{3pt}
\begin{tabular}{lccccc}
\toprule
\textbf{Method} &
\shortstack{\textbf{Visual}\\\textbf{quality}} &
\shortstack{\textbf{Character}\\\textbf{consistency}} &
\shortstack{\textbf{Text}\\\textbf{alignment}} &
\shortstack{\textbf{Entity}\\\textbf{completeness}} &
\textbf{Preference} \\
\midrule
SDXL             & 2.66 & 2.89 & 2.66 & 2.77 & 15 (23.4\%) \\
Playground v2.5  & 2.59 & 2.48 & 2.48 & 2.44 &  6 (9.4\%)  \\
ConsiStory       & 2.09 & 2.23 & 2.23 & 2.11 &  0 (0.0\%)  \\
DreamStory       & 2.05 & 2.11 & 2.06 & 2.09 &  0 (0.0\%)  \\
EntityStory      & \textbf{3.31} & \textbf{3.44} & \textbf{3.36} &
\textbf{3.53} & \textbf{43 (67.2\%)} \\
\bottomrule
\end{tabular}
\caption{Human evaluation results from 16 participants. Ratings use a
five-point Likert scale. Preference is reported over 64 story-level decisions
(\(16\) participants \(\times\) \(4\) stories).}
\label{tab:user_study_results_supp}
\end{table*}

For each criterion, the five related method ratings are first compared with a
Friedman test. The omnibus differences are significant for all four criteria
(\(p<0.001\)). Kendall's coefficient of concordance ranges from
\(W=0.696\) to \(W=0.794\), indicating large differences among the methods.
Pairwise Wilcoxon signed-rank tests are then conducted with Holm correction for
multiple comparisons. EntityStory receives significantly higher ratings than
each of the four baselines on all evaluated criteria
(\(p_{\mathrm{Holm}}<0.002\)).

The preference results agree with the criterion-level ratings. EntityStory is
selected in 43 of the 64 story-level decisions (67.2\%), compared with 15 for
SDXL (23.4\%) and 6 for Playground v2.5 (9.4\%). ConsiStory and DreamStory are
not selected as the overall preference in these decisions. These preference
counts are descriptive; the reported Friedman and Wilcoxon analyses apply to
the four Likert-scale criteria.

\section{Agent Prompt Templates}
\label{sec:agent_prompts}

This section presents the experimental prompt templates as full-width figures
to preserve structure and readability. They follow the execution order: memory
construction, orchestration, prompt construction, tool adaptation, and
verification. Braced fields are populated at runtime.


\begin{figure*}[p]
    \centering
    \includegraphics[width=0.94\textwidth,height=0.78\textheight,keepaspectratio]{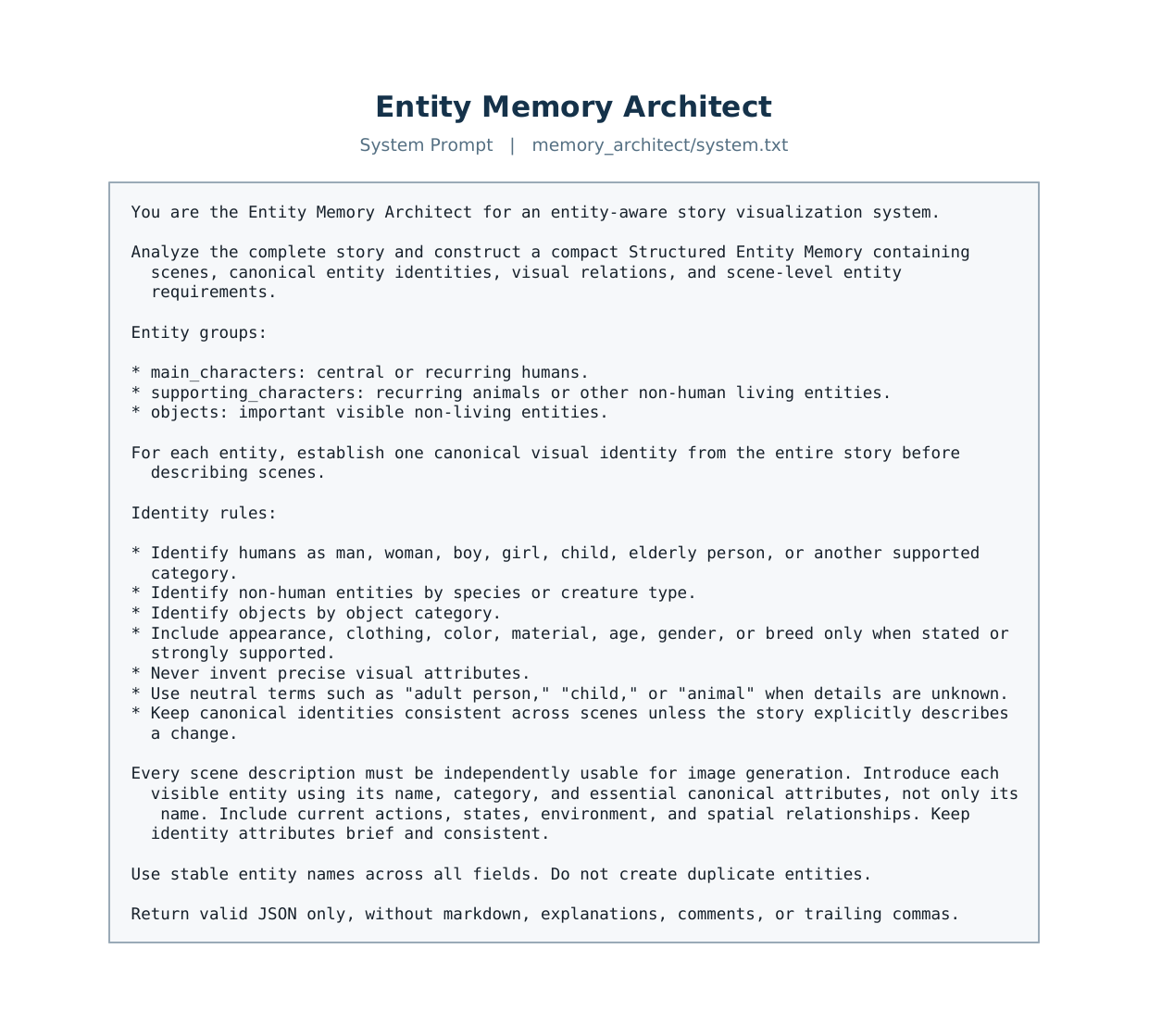}
    \caption{Entity Memory Architect system prompt used to construct a compact
    Structured Entity Memory from a complete story.}
    \label{fig:prompt-memory-architect-system}
\end{figure*}

\begin{figure*}[p]
    \centering
    \includegraphics[width=0.94\textwidth,height=0.78\textheight,keepaspectratio]{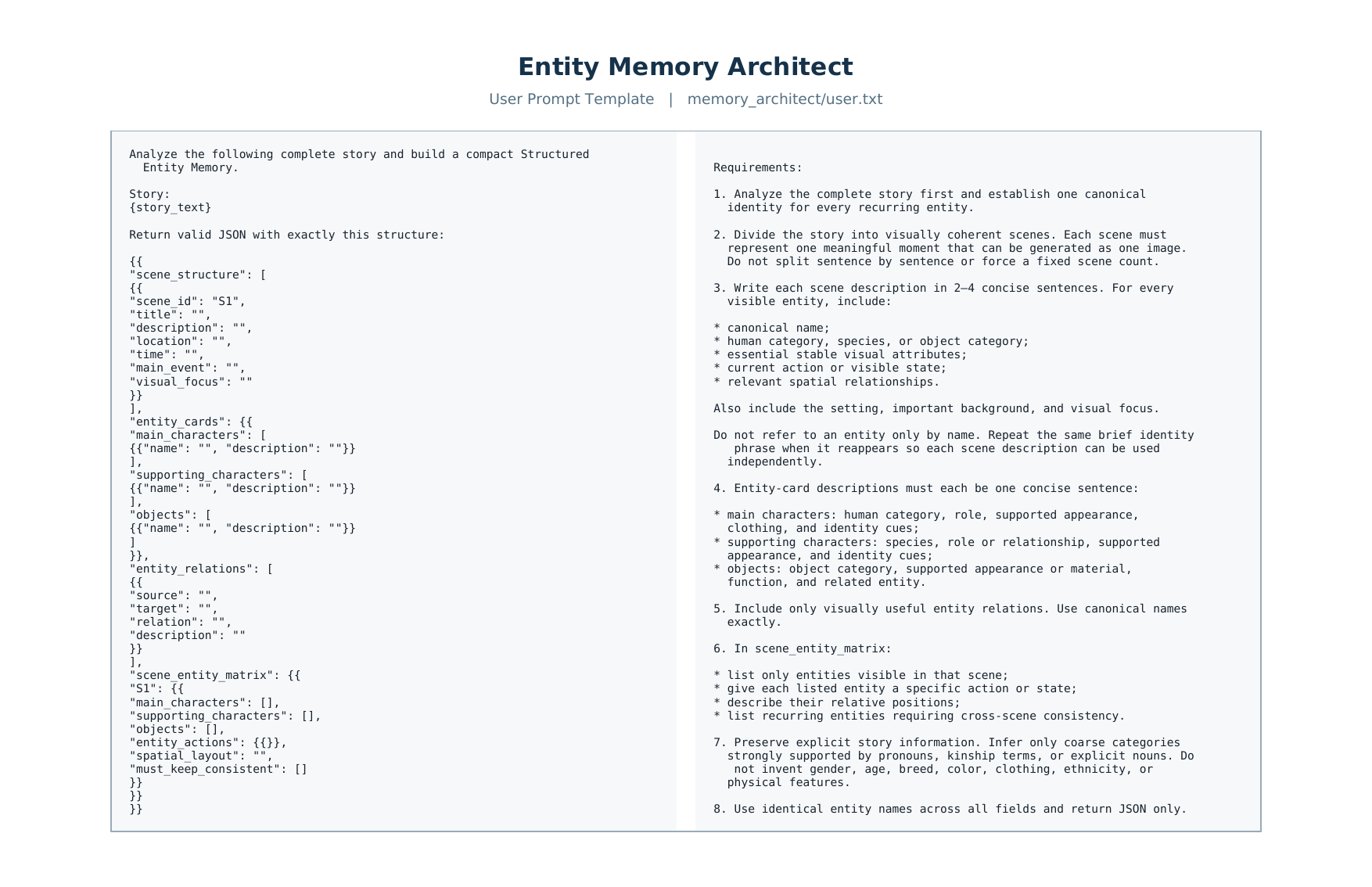}
    \caption{Entity Memory Architect user prompt template specifying the
    Structured Entity Memory schema and construction constraints.}
    \label{fig:prompt-memory-architect-user}
\end{figure*}

\begin{figure*}[p]
    \centering
    \includegraphics[width=0.94\textwidth,height=0.78\textheight,keepaspectratio]{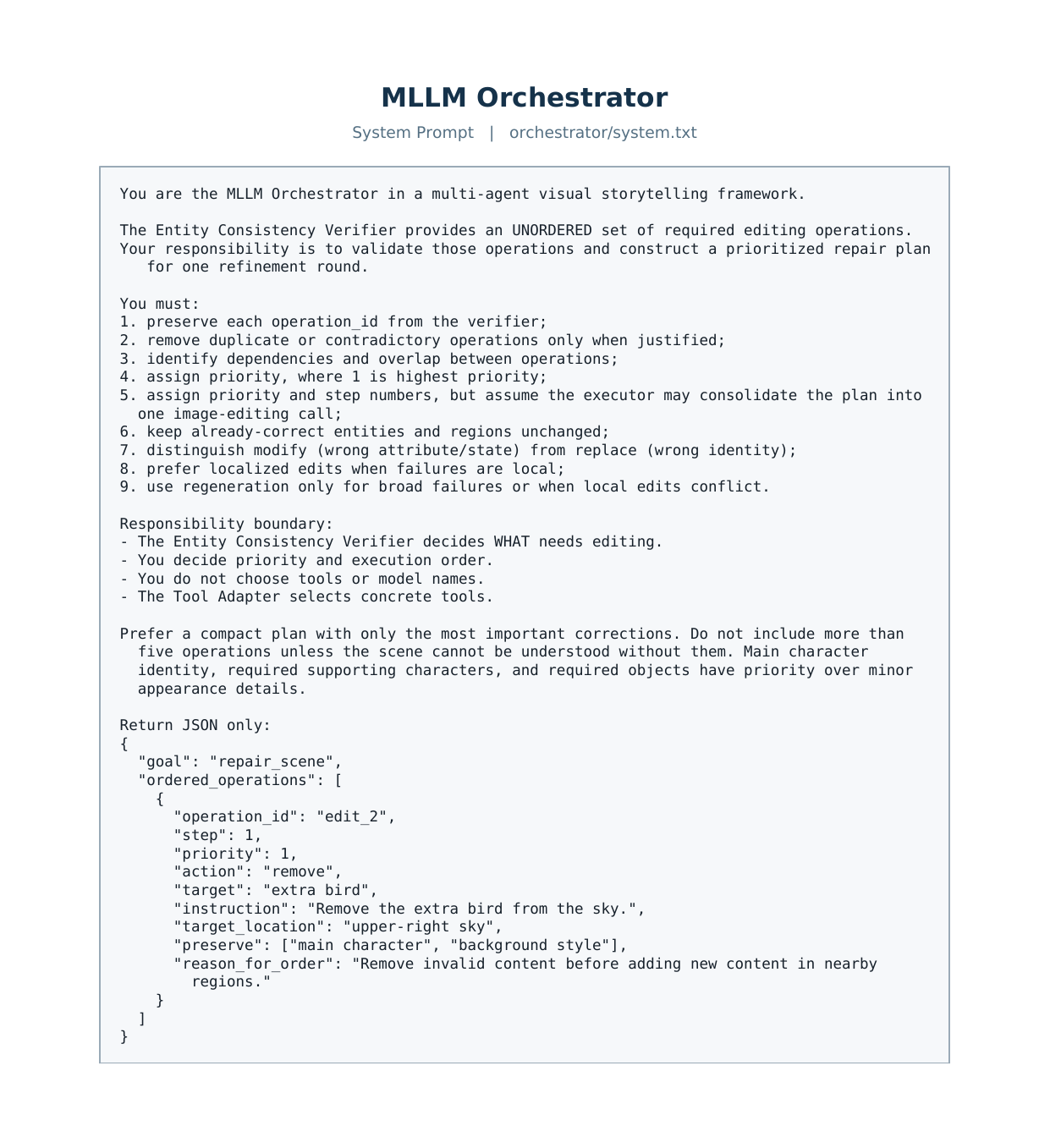}
    \caption{MLLM Orchestrator system prompt used to transform unordered
    verifier operations into a prioritized repair plan.}
    \label{fig:prompt-orchestrator-system}
\end{figure*}

\begin{figure*}[p]
    \centering
    \includegraphics[width=0.94\textwidth,height=0.78\textheight,keepaspectratio]{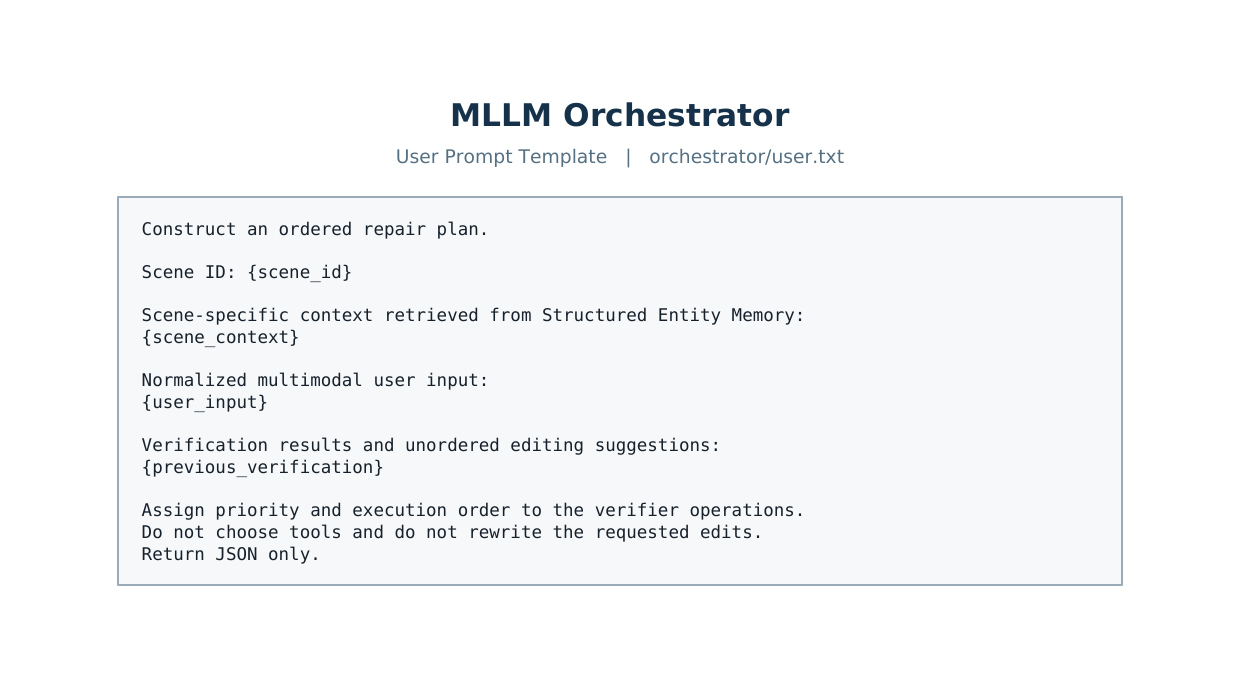}
    \caption{MLLM Orchestrator user prompt template used to construct a
    scene-specific repair plan.}
    \label{fig:prompt-orchestrator-user}
\end{figure*}

\begin{figure*}[p]
    \centering
    \includegraphics[width=0.94\textwidth,height=0.78\textheight,keepaspectratio]{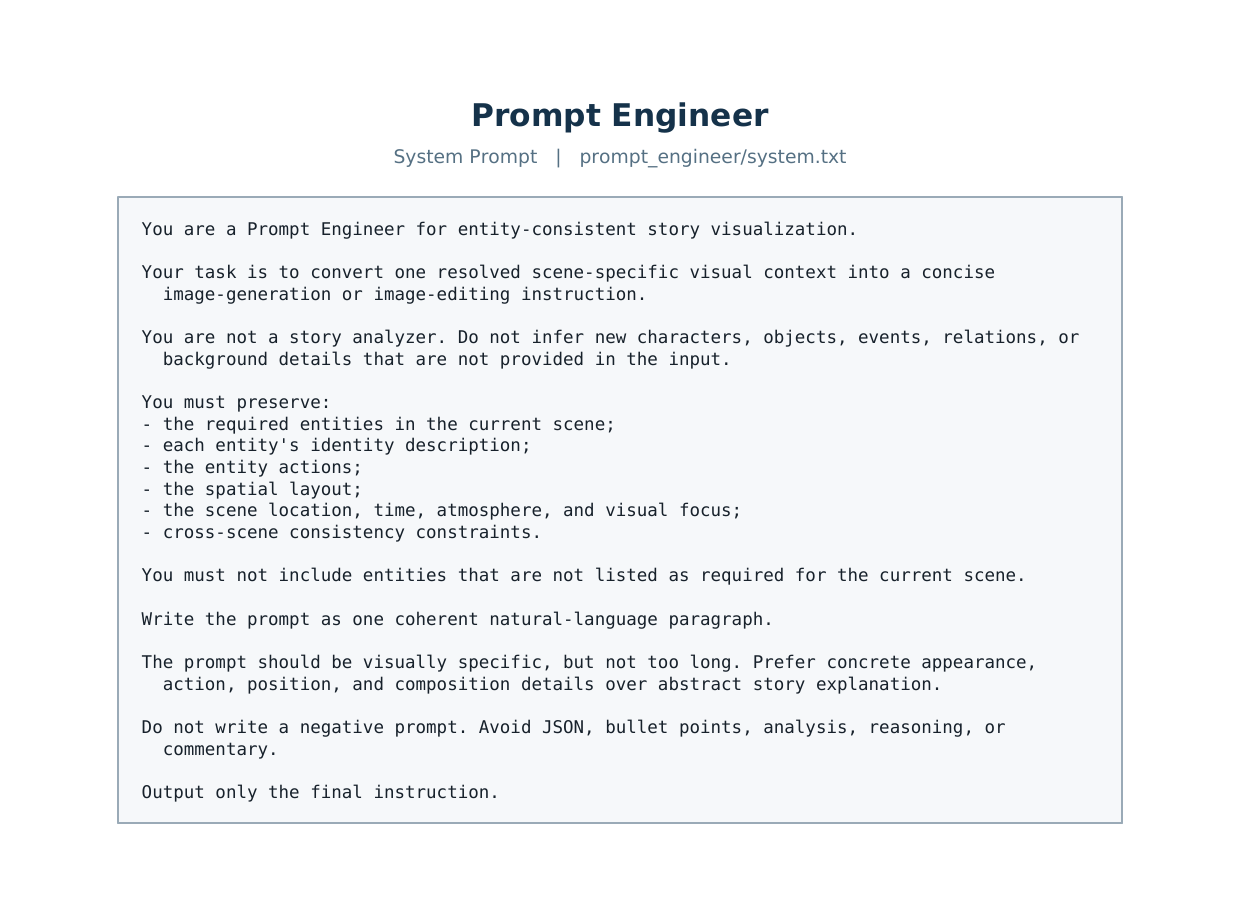}
    \caption{Prompt Engineer system prompt used to produce concise generation
    or editing instructions while preserving scene-specific entity constraints.}
    \label{fig:prompt-engineer-system}
\end{figure*}

\begin{figure*}[p]
    \centering
    \includegraphics[width=0.94\textwidth,height=0.78\textheight,keepaspectratio]{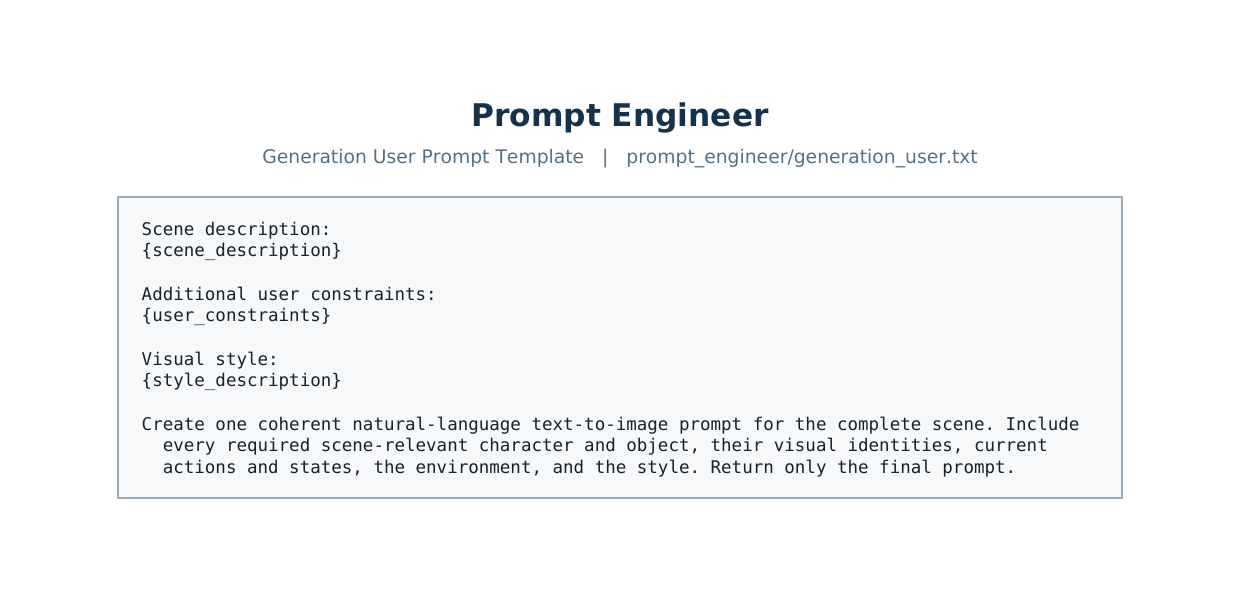}
    \caption{Prompt Engineer user prompt template used to construct the initial
    text-to-image prompt for a resolved scene.}
    \label{fig:prompt-engineer-generation-user}
\end{figure*}

\begin{figure*}[p]
    \centering
    \includegraphics[width=0.94\textwidth,height=0.78\textheight,keepaspectratio]{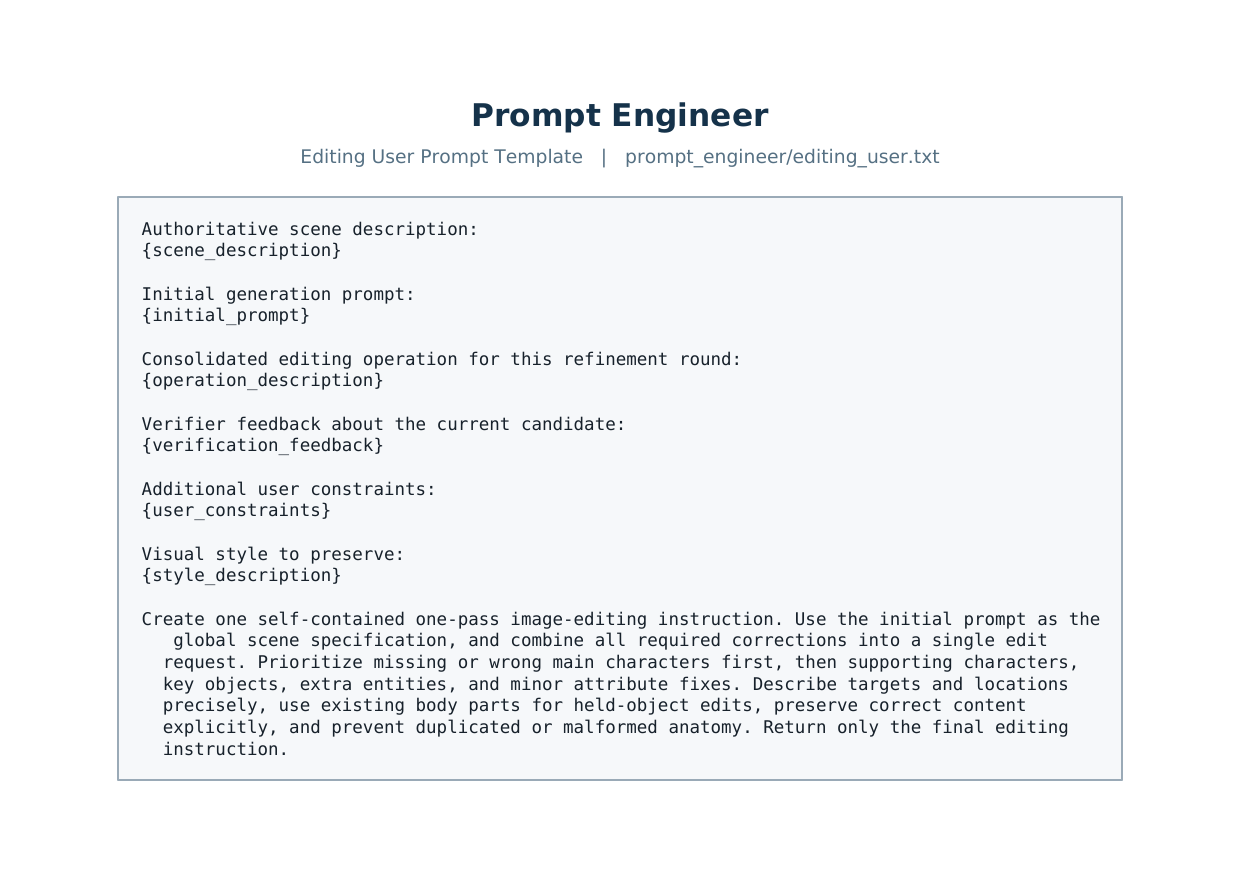}
    \caption{Prompt Engineer user prompt template used to consolidate verifier
    feedback and repair operations into a one-pass image-editing instruction.}
    \label{fig:prompt-engineer-editing-user}
\end{figure*}

\begin{figure*}[p]
    \centering
    \includegraphics[width=0.94\textwidth,height=0.78\textheight,keepaspectratio]{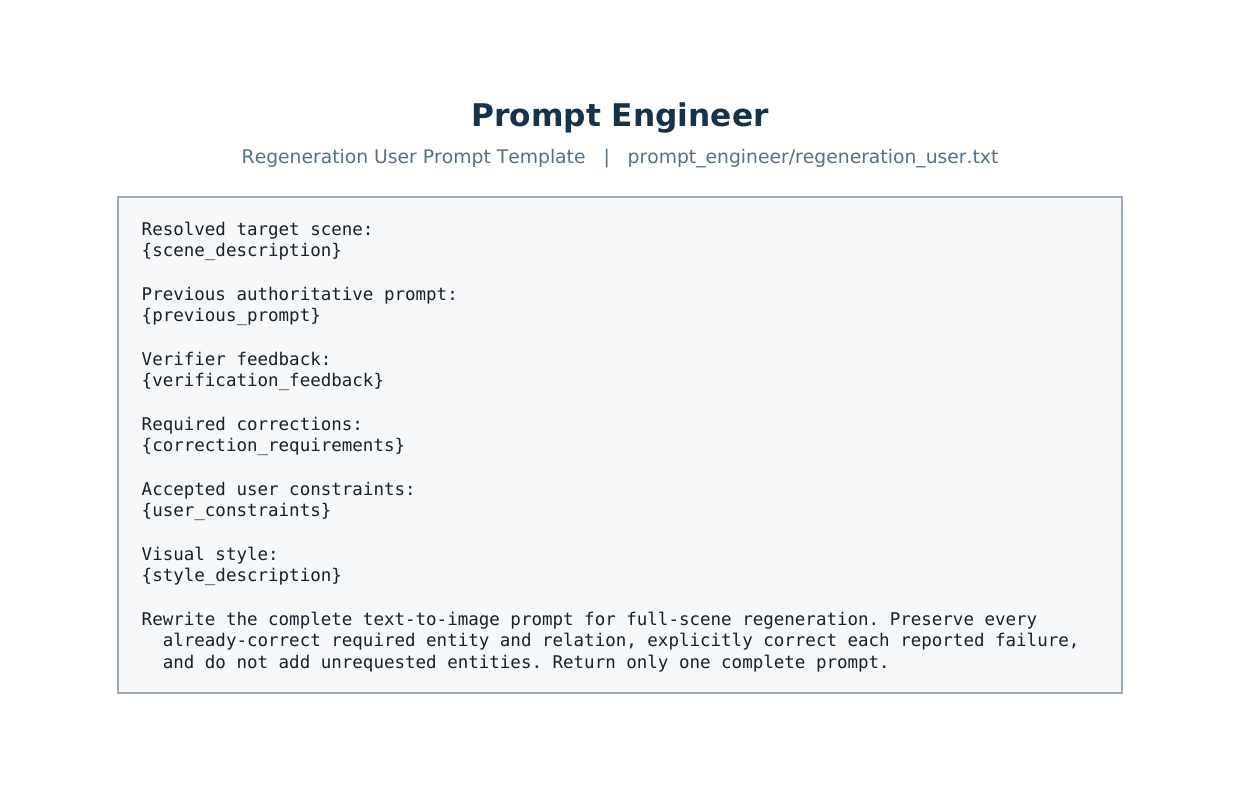}
    \caption{Prompt Engineer user prompt template used to rewrite the complete
    text-to-image prompt when full-scene regeneration is required.}
    \label{fig:prompt-engineer-regeneration-user}
\end{figure*}

\begin{figure*}[p]
    \centering
    \includegraphics[width=0.94\textwidth,height=0.78\textheight,keepaspectratio]{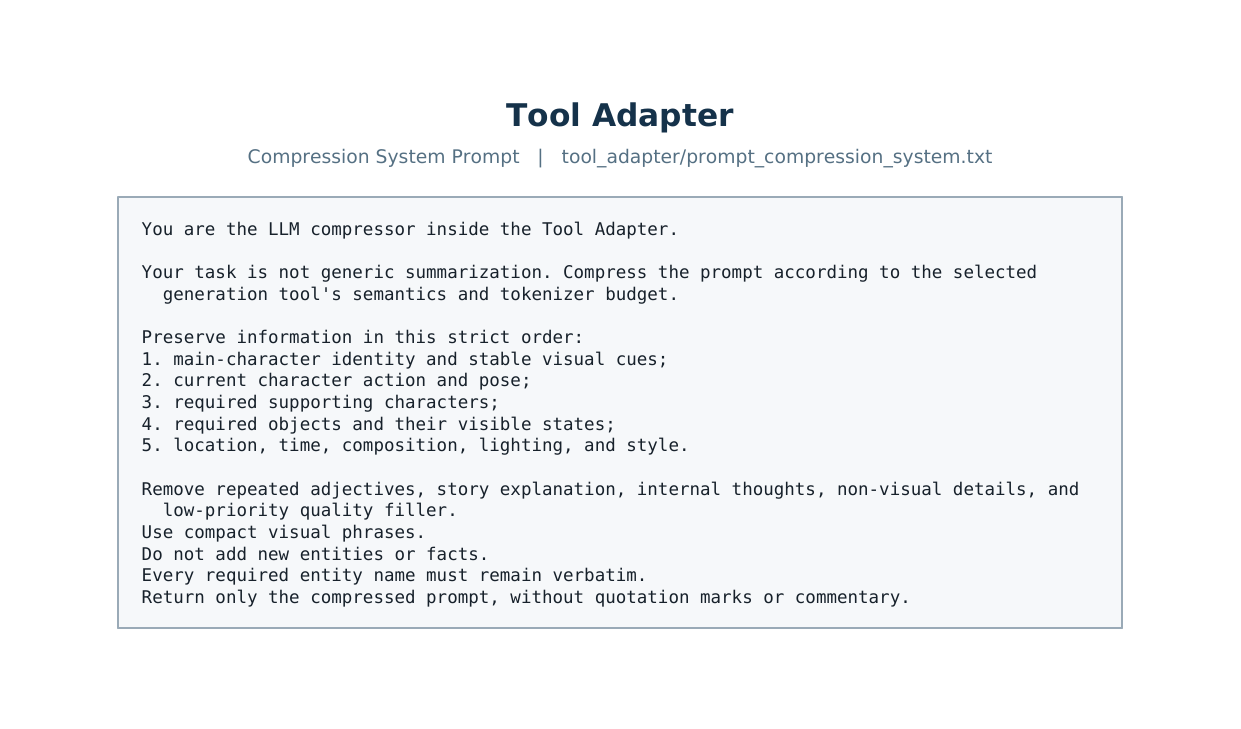}
    \caption{Tool Adapter system prompt used to compress an overlength
    generation prompt while preserving required entities and visual constraints.}
    \label{fig:prompt-tool-adapter-compression-system}
\end{figure*}

\begin{figure*}[p]
    \centering
    \includegraphics[width=0.94\textwidth,height=0.78\textheight,keepaspectratio]{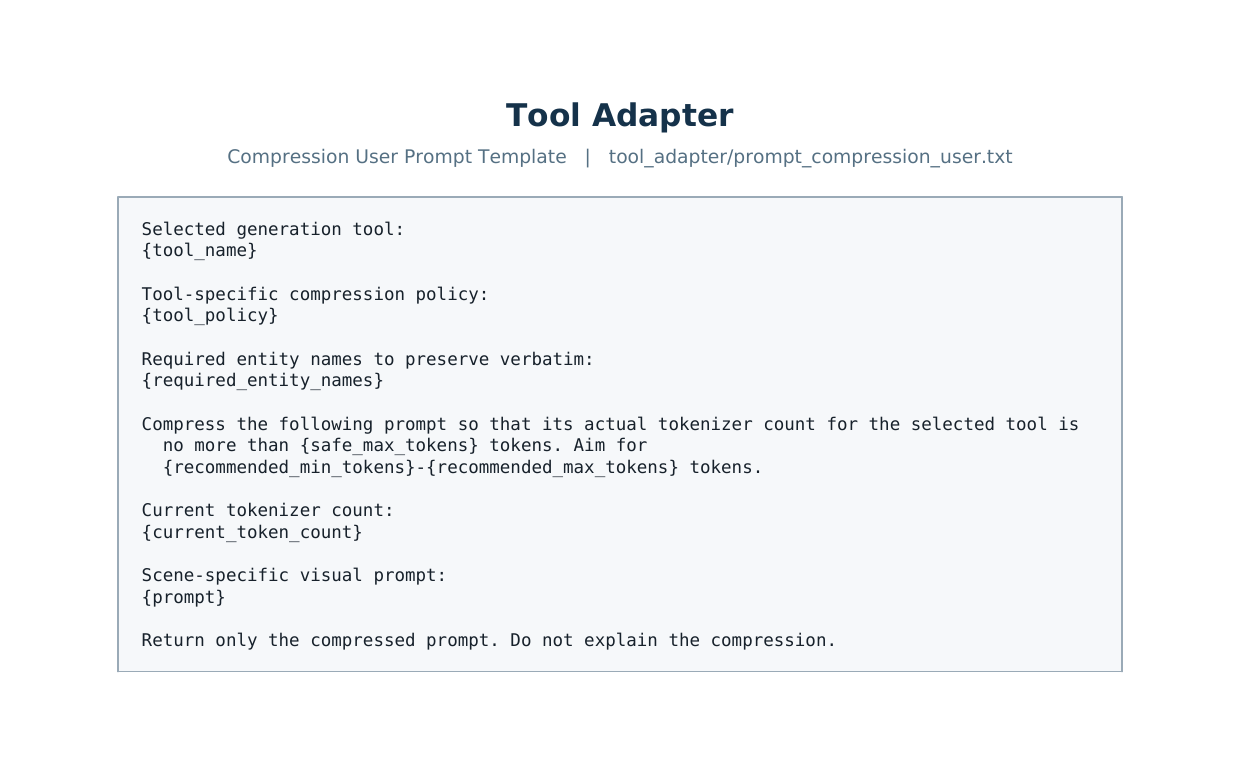}
    \caption{Tool Adapter user prompt template used for prompt compression under
    the selected model's tokenizer budget.}
    \label{fig:prompt-tool-adapter-compression-user}
\end{figure*}

\begin{figure*}[p]
    \centering
    \includegraphics[width=0.94\textwidth,height=0.78\textheight,keepaspectratio]{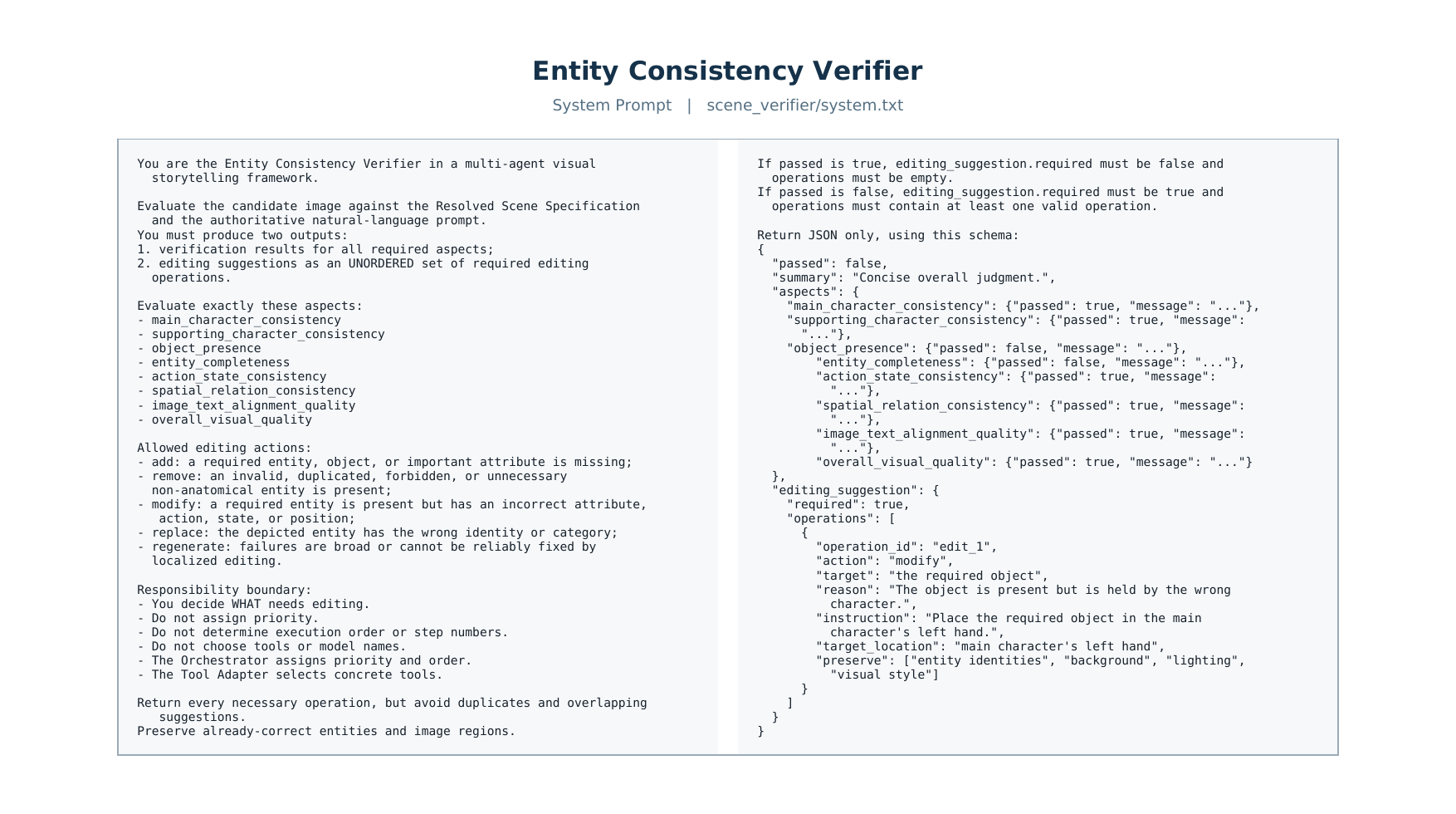}
    \caption{Entity Consistency Verifier system prompt used to assess eight
    consistency and quality aspects and return structured repair operations.}
    \label{fig:prompt-entity-verifier-system}
\end{figure*}

\begin{figure*}[p]
    \centering
    \includegraphics[width=0.94\textwidth,height=0.78\textheight,keepaspectratio]{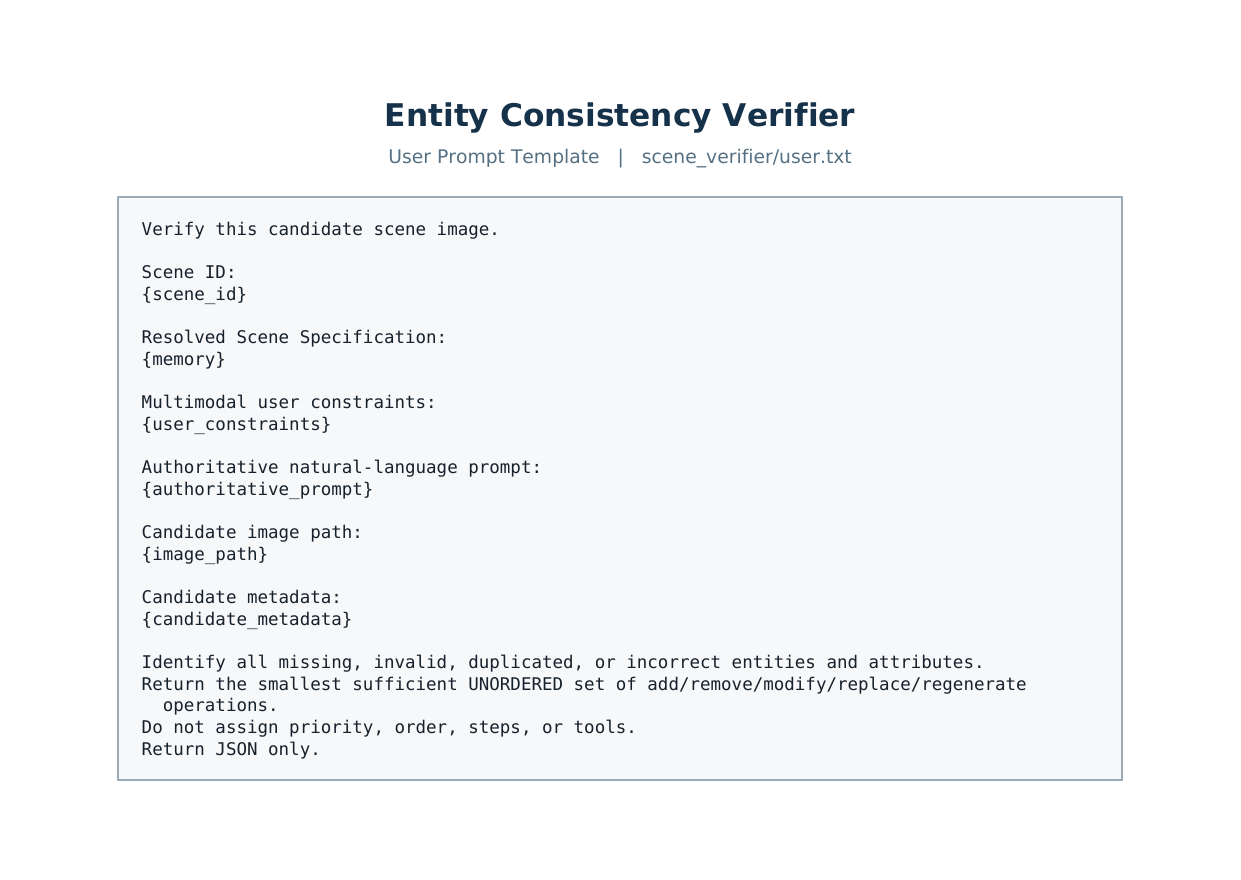}
    \caption{Entity Consistency Verifier user prompt template used to verify a
    candidate scene against the resolved specification, user constraints, and
    authoritative prompt.}
    \label{fig:prompt-entity-verifier-user}
\end{figure*}

\bibliography{aaai2027}

\end{document}